\documentclass[10pt,twocolumn,letterpaper]{article}

\usepackage[pagenumbers]{cvpr} % To force page numbers, e.g. for an arXiv version
\usepackage{multirow}

\definecolor{yesgreen}{rgb}{0.13,0.55,0.13}
\definecolor{nored}{rgb}{0.80,0.10,0.10}
\newcommand{\yes}{\textcolor{yesgreen}{\checkmark}}
\newcommand{\no}{\textcolor{nored}{$\times$}}

\newcommand{\dataset}{\textit{SteerSet-3D}\xspace}
\newcommand{\supp}{Supp\xspace}

\definecolor{cvprblue}{rgb}{0.21,0.49,0.74}
\usepackage[pagebackref,breaklinks,colorlinks,allcolors=cvprblue]{hyperref}
\newcommand{\minisection}[1]{\vspace{0.005in} \noindent {\bf #1}}
\newcommand{\ourmethod}{\textit{SteerSlider}\xspace}

\def\confName{CVPR}
\def\confYear{2027}

\title{SteerSlider: Continuous Appearance Editing of 3D Assets}

\author{
Yiping Han$^{1,4*}$ \quad
Andrea Rigo$^{2*}$ \quad
Tao Wu$^{1,4}$ \quad
Serkan Sulun$^{1}$ \quad
Muhammad Atif Butt$^{1,4}$ \\
Luca Stornaiuolo$^{3}$ \quad
Joost van de Weijer$^{1,4}$ \quad
Alexandra Gomez-Villa$^{1,4}$ \\[0.6em]
{\normalsize $^{1}$Computer Vision Center \quad
$^{2}$University of Trento \quad
$^{3}$Toretei Srl \quad
$^{4}$Universitat Aut\`onoma de Barcelona} \\[0.3em]
{\tt\small \{yhan, taowu, serkan, mabutt, joost, agomezvi\}@cvc.uab.es} \\
{\tt\small andrea.rigo@unitn.it \quad luca.stornaiuolo@polimi.it} \\[0.3em]
{\normalsize $^{*}$Equal contribution} \quad
{\normalsize Project page: \url{https://hyping111.github.io/SteerSlider/}}
}

\begin{document}
\twocolumn[{%
\renewcommand\twocolumn[1][]{#1}%
\maketitle
\begin{center}
    \centering
    \captionsetup{type=figure}    
    \vspace{-9mm}
    \includegraphics[width=0.999\textwidth]{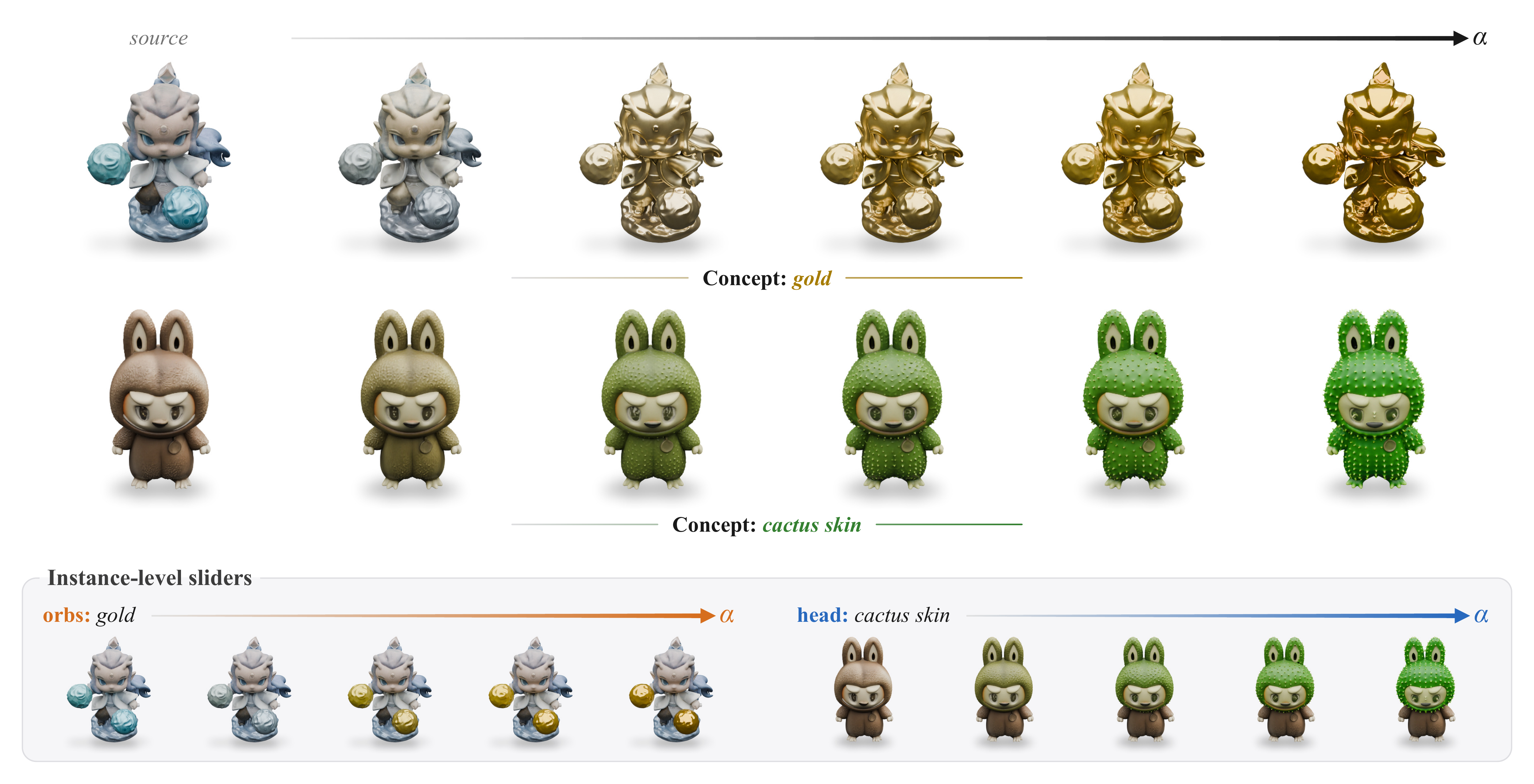}
    \vspace{-6mm}
    \captionof{figure}
    {Given an image of an asset and a text prompt, \ourmethod steers a frozen image-to-3D generator to move the asset continuously toward the named concept as the strength $\alpha$ increases. \emph{Top:} global sliders change the whole asset, including its surface geometry. \emph{Bottom:} combined with a part segmentation method, the same slider can be restricted to a region of the asset, such as the orbs or the cap.}
    \label{fig:teaser}
    \vspace{-1mm}
\end{center} 
}]

\begin{abstract}
Generative models now produce high-quality 3D assets in seconds, but refining them requires fine control over appearance: making a car slightly more rusted, or turning a statue partway to gold. Semantic sliders provide this control: a text prompt names the attribute, and a single scalar sets how far the result moves from its original appearance toward it. Existing methods provide only part of this: 2D sliders lose 3D consistency when lifted to 3D one strength at a time, 3D editing methods return a single result with no strength control, and 3D morphing requires a target asset instead of a text prompt. Steerable visual representations have shown that a text prompt can select what a frozen vision encoder represents among the content already in an image. We show that text can also transform that content: given an image and an attribute prompt, we train a text-conditioned encoder to output the features of that image as if the attribute had been applied, supervised only by a 2D image editor and without any paired 3D data. Because image-to-3D generators are conditioned on exactly these features, a path between the original and the transformed features becomes a slider inside the generator. The result is SteerSlider, to the best of our knowledge the first semantic slider for 3D assets. It outperforms 2D sliders lifted to 3D on all slider and edit metrics, with \textbf{2.2×} smoother transitions. 
\end{abstract}

\section{Introduction}

Recent advances in 3D generative modeling now let us synthesize high-quality assets from a text prompt or a single image in seconds. However, they are still far from production-ready. In games, film, and product design, an asset is rarely accepted as first generated. It must be adjusted, refined, and aligned with an artistic vision and technical constraints~\cite{wu2026production}. Current generative models offer little support for this process.

Refining an asset is largely a matter of fine control over its appearance. An artist wants a car slightly more rusted, or a statue more overgrown with moss, while the object itself stays the same. Such a request has two parts: which attribute to change, and by how much. Language is well suited to the first, but not to the second: there is no reliable way to phrase ``slightly more'', and rewording a prompt usually produces a different asset rather than a small step from the current one. The amount is better set by a slider, a single scalar that moves the asset smoothly from its original appearance toward the named attribute. Such a control is known as a \emph{semantic slider} and has been widely studied for images~\cite{gandikota2024concept,endo2026flowslider,parihar2026kontinuous}. For 3D assets, it must be (i) \emph{semantic}: the attribute is specified by text alone, without a target image or asset; (ii) \emph{continuous}: the strength is set by one scalar, and every intermediate value yields a valid result; and (iii) \emph{3D-consistent}: all slider positions decode to coherent assets that preserve the identity of the input. To our knowledge, no existing method satisfies all three.

Existing approaches each provide two of these three properties
(\cref{tab:positioning}). \emph{2D sliders}~\cite{gandikota2024concept,endo2026flowslider,parihar2026kontinuous}
are semantic and continuous, but must be lifted to 3D one strength at a time, and independent generations change shape and pose abruptly between neighboring slider steps~\cite{sun2026morphany3d,liu2026interp3d,wu2026dide}.
\emph{Instruction-guided 3D editing}~\cite{ye2025nano3d,zhou2026anchorflow}
is semantic and natively 3D, but produces a single edited asset per instruction, with no explicit strength input. \emph{3D morphing}~\cite{sun2026morphany3d,liu2026interp3d}
is continuous and 3D-consistent, but needs a target image or asset for every source and every attribute. A semantic slider for 3D should act inside the 3D generator, yet training one directly would require pairs of 3D
assets that differ in a single attribute, which existing 3D datasets rarely provide~\cite{wu2026production}.

Our key observation is that this control does not have to be learned from 3D data. Modern image-to-3D generators do not see the input image directly. They are conditioned on features from a pretrained 2D vision encoder, which the 3D model attends to throughout generation~\cite{xiang2025trellis,xiang2025trellis2}. These features are therefore the interface between the image and the 3D generator, and changing them changes the asset. Recent work on steerable visual representations~\cite{ruthardt2026steerable} shows that the features of a frozen encoder can be made to depend on a text prompt, which \emph{selects} what the features represent among the content already in the image. We show that text can also \emph{transform} that content. We train the same kind of text-conditioned encoder to output the features an image would have if its object had an attribute it does not show. Given an image of a toy character and the prompt ``gold'', the transformed features describe the same character made of gold (\cref{fig:teaser}). The attribute reaches the encoder as the embedding of a frozen, pretrained text encoder, not as a token learned for each attribute. One encoder therefore serves every attribute, with no per-attribute training
as in 2D sliders~\cite{gandikota2024concept}, and it extends to attributes never seen in training.

We build semantic sliders for 3D on this path. The generator is conditioned on the original and the transformed features, and a single scalar sets how much each contributes. Its weights are unchanged, and the coarse structure of the asset is generated once and shared by all slider positions. Increasing the scalar turns the character to gold step by step, which yields a slider that is semantic, continuous, and 3D-consistent.

In summary, our contributions are:
\begin{itemize}
    \item We introduce a text-conditioned encoder that predicts attribute-edited visual representations from frozen image features, enabling the incorporation of text-specified attributes absent from the input. The encoder learns through cosine alignment with frozen-encoder embeddings of editor-generated images.
    \item We introduce \ourmethod, the first semantic slider for 3D assets. It interpolates between the original and the transformed features inside an image-to-3D generator, and requires no paired 3D data.
    \item We release \dataset, with 728k source--edit view pairs over 1.4k concepts and 3D reference assets for evaluation. On it, \ourmethod outperforms 2D sliders lifted to 3D on all slider and edit metrics, and keeps its slider behavior and prompt alignment on held-out concepts.
\end{itemize}

\section{Related Work}
No existing method provides semantic sliders for 3D assets directly, but one could be assembled from three lines of work: lifting a 2D slider to 3D, varying the strength of a 3D editing method, or morphing between a source and an edited target. \cref{tab:positioning} summarizes what each route provides, and we discuss them in turn.

\begin{table}[t]
\centering
\caption{\textbf{Routes to a 3D slider.} Each existing route provides only two of the three requirements. $^\ast$The edit is given as an image produced by a 2D editor.}
\label{tab:positioning}
\vspace{-3mm}
\small
\setlength{\tabcolsep}{4pt}
\resizebox{\linewidth}{!}{
\begin{tabular}{@{}l l c c c@{}}
\toprule
Route & Edit specified by & Semantic & Continuous & 3D-consistent \\
\midrule
2D slider + lifting~\cite{gandikota2024concept,parihar2026kontinuous,endo2026flowslider} & text & \yes & \yes & \no \\
3D editing~\cite{ye2025nano3d,zhou2026anchorflow} & text or edited image$^\ast$ & \no & \no & \yes \\
3D morphing~\cite{sun2026morphany3d,liu2026interp3d} & target image or asset & \no & \yes & \yes \\
\ourmethod & text & \yes & \yes & \yes \\
\bottomrule
\end{tabular}
}
\vspace{-5mm}
\end{table}

\minisection{2D semantic sliders.}
Semantic sliders have so far been mostly studied for images. Concept Sliders~\cite{gandikota2024concept} learn a low-rank adapter per concept, whose scale sets the strength of the attribute while unrelated content is largely preserved. More recent work removes the need for per-concept training. Kontinuous Kontext~\cite{parihar2026kontinuous} adds a scalar strength input to an instruction-based editor, so that one model provides a slider for any edit the editor supports. FlowSlider~\cite{endo2026flowslider} is training-free. It separates the FlowEdit~\cite{kulikov2025floweditinversionfreetextbasedediting} update into a fidelity term and a steering term, and scales only the latter. 
All of these sliders act on a single image. Lifting them to 3D means editing a view and reconstructing each slider strength with an image-to-3D model, as an independent generation. Geometry and unseen regions may then change along with the attribute~\cite{ye2025nano3d,zhou2026anchorflow}, and neighboring strengths may differ in ways unrelated to it~\cite{sun2026morphany3d,liu2026interp3d}.
In contrast, \ourmethod steers the conditioning of the 3D generator itself, so every strength yields a single 3D asset over a shared structure.

\minisection{3D editing.}
Instruction-guided 3D editing shares our goal of changing an existing asset according to a semantic description, and recent methods do so natively in the latent space of 3D generators. Nano3D~\cite{ye2025nano3d} integrates flow-based editing into TRELLIS and merges voxels and structured latents by region to preserve unedited content. AnchorFlow~\cite{zhou2026anchorflow} aligns the source and target flow trajectories through a shared latent anchor. Both produce a single edited asset per instruction; the strength of the edit is not an input and can be varied only through sampling hyperparameters, whose suitable values depend on the type of edit~\cite{zhou2026anchorflow}. \ourmethod instead takes the strength as an explicit input, with the sampler fixed.

\minisection{3D morphing.}
3D morphing methods aim to generate smooth transitions between existing 3D assets while maintaining geometric and appearance coherence. MorphAny3D~\cite{sun2026morphany3d} leverages structured latent representations and attention-based feature blending to produce coherent morphing sequences. Interp3D~\cite{liu2026interp3d} combines condition-space interpolation, structured-latent guidance, and texture fusion to improve geometric and visual consistency during transitions. Both endpoints must be given, so morphing toward a text-specified concept first requires generating a target asset, which also fixes the range of the transition. \ourmethod needs only the text and sets the strength directly.

\section{Methodology}
\label{sec:method}
\ourmethod has two parts. A text-conditioned encoder produces the two endpoints of the slider: the features of the input image, and the features it would have with the named attribute (\cref{sec:transform}). An interpolation rule then produces every state in between from a single scalar $\alpha$. We define the rule first on the features themselves, which lets us verify the intermediate states without any generator (\cref{sec:slider}), and then inside the cross-attention of the 3D generator, which is what \ourmethod uses for 3D assets (\cref{sec:slider3d}).

\subsection{Preliminaries}

\minisection{Image-to-3D generation.}
TRELLIS.2~\cite{xiang2025trellis2} is a three-stage image-to-3D generator built on compact structured latents. A frozen DINOv3~\cite{simeoni2025dinov3} vision encoder $E$ first extracts the conditioning features from the image $x$:
\begin{equation}
    \mathbf{F} = E(x)\in\mathbb{R}^{N\times d},
\end{equation}
where $N$ is the number of visual tokens and $d$ is their dimension. Conditioned on $\mathbf{F}$, three flow-matching \cite{lipman2023flowmatchinggenerativemodeling,liu2022flowstraightfastlearning} Diffusion Transformers \cite{dits} successively generate a sparse voxel structure $\mathcal{S}$, geometry latents $\mathbf{z}_g$, and material latents $\mathbf{z}_m$:
\begin{equation}
\begin{aligned}
\mathcal{S} &\sim p_{\psi_s}(\mathcal{S}\mid\mathbf{F}),\\
\mathbf{z}_g &\sim p_{\psi_g}(\mathbf{z}_g\mid\mathcal{S},\mathbf{F}),\\
\mathbf{z}_m &\sim p_{\psi_m}(\mathbf{z}_m\mid\mathbf{z}_g,\mathcal{S},\mathbf{F}).
\end{aligned}
\label{eq:trellis2}
\end{equation}
The latents are decoded into a textured mesh with physically based rendering (PBR) materials. Each stage combines the conditioning features $\mathbf{F}$ with the previous stages' outputs using cross-attention.

\minisection{Steerable visual representations.}
SteerViT~\cite{ruthardt2026steerable} guides the activations of a pretrained ViT using text prompts for conditioning, while keeping the model backbone frozen. A frozen text encoder $\tau$ embeds the prompt $c$, and a trainable MLP $\phi$ projects normalized text embeddings to ViT's visual domain, $\mathbf{u}=\phi\left(\tau(c)/\|\tau(c)\|\right)$. Trainable gated cross-attention layers are inserted before every other transformer block. At each such block $l$, the image tokens $\mathbf{h}$ attend to the text tokens:
\begin{equation}
    \mathbf{h}' = \mathbf{h}+\tanh(g_l)\,\mathrm{CA}_l\!\left(\mathrm{LN}(\mathbf{h}),\mathbf{u}\right),
    \label{eq:adapter}
\end{equation}
where $\mathrm{CA}_l$ is a cross-attention layer with image tokens as queries and text tokens as keys and values, and $\mathrm{LN}$ is layer normalization. The scalar gates $g_l$ are initialized to zero, so the encoder initially reproduces the original features. Adjusting the gates at inference would move the features between the original and the text-conditioned representations; we keep them fixed at their trained values and define the slider elsewhere (\cref{sec:slider}). SteerViT is trained with referential segmentation, where the prompt contains a region or object from the image and the patch features are steered to localize it. Under this objective, the text only \emph{selects} which parts of the existing image content the features focus on. It provides no supervision for prompts that name an attribute the image does not show, which is the case that editing requires.

\subsection{Transforming visual features with text}
\label{sec:transform}

We keep the SteerViT architecture but replace its referential-segmentation objective. Rather than selecting content already present in the image, the concept specifies an attribute the image lacks, and the encoder is trained to output the features the image would have with that attribute (\cref{fig:feature_steer}). For ``Lego bricks'', SteerViT highlights visible Lego bricks, whereas ours yields the object made of Lego.

\minisection{Text-conditioned encoder.}
We insert the gated cross-attention layers from \cref{eq:adapter} into vision encoder $E$ and use a frozen CLIP text encoder~\cite{radford2021clip} $\tau$. We denote the resulting text-conditioned encoder by $f_\theta(x,c)$, where $\theta$ comprises the MLP $\phi$, the cross-attention layers $\mathrm{CA}_l$, and the gates $g_l$. Unlike per-attribute sliders~\cite{gandikota2024concept}, which learn separate parameters for every attribute, $f_\theta$ shares one set of
parameters across all prompts, so it can be applied to attributes outside the training set (\cref{tab:generalization_main}).

\minisection{Supervision from a 2D editor.}
Training requires examples of the same image before and after an attribute change. We obtain them from a pretrained image editor. For an image $x$ and each of the $K$ attribute prompts $c_1,\dots,c_K$ applied to it ($K$ may differ between images), the editor produces an image $y_k$ that shows the content of $x$ with attribute $c_k$ (\cref{sec:dataset}). The features of the edited image under the frozen encoder are the target $\mathbf{T}_k$, and the text-conditioned encoder predicts them from the original image and the prompt as $\hat{\mathbf{F}}_k$:
\begin{equation}
\mathbf{T}_k=E(y_k),\qquad \hat{\mathbf{F}}_k=f_\theta(x,c_k).
\end{equation}
We supervise the prediction with a token-level cosine loss:
\begin{equation}
\mathcal{L}_{\mathrm{edit}}
=\frac{1}{N}\sum_{t=1}^{N}
\left(1-\cos\left(\hat{\mathbf{F}}_{k,t},\mathbf{T}_{k,t}\right)\right),
\label{eq:ledit}
\end{equation}
where $t$ indexes the visual tokens. The editor is needed only to build the training set. At inference, $f_\theta$ maps an image and a prompt to transformed features in a single forward pass.

\minisection{Attribute supervision.}
The difference between the features of the original image, $\mathbf{F}=E(x)$, and those of its edit, $\mathbf{T}_k$, is not due to the attribute alone. The editor also changes shading, saturation, and fine detail regardless of the prompt. $\mathcal{L}_{\mathrm{edit}}$ does not tell the two parts apart: a prediction that reproduces the shared change and follows the prompt only roughly already has a low loss. We therefore add supervision on what distinguishes one attribute from another.
As a reference, we precompute for each object and view the average of the targets over its $K$ training attributes,
\begin{equation}
\bar{\mathbf{T}}=\frac{1}{K}\sum_{j=1}^{K}\mathbf{T}_j,
\label{eq:generic}
\end{equation}
and train the encoder to predict it from a neutral prompt $c_\varnothing$ (``an object''). With $\hat{\mathbf{F}}_\varnothing=f_\theta(x,c_\varnothing)$,
\begin{equation}
\mathcal{L}_{\varnothing}
=\frac{1}{N}\sum_{t=1}^{N}
\left(1-\cos\left(\hat{\mathbf{F}}_{\varnothing,t},\bar{\mathbf{T}}_{t}\right)\right).
\label{eq:lnull}
\end{equation}
The deviation of a target from this reference is specific to its attribute. Let $\mathbf{R}_k=\mathbf{T}_k-\bar{\mathbf{T}}$ be the target residual and $\mathbf{D}_k=\hat{\mathbf{F}}_k-\hat{\mathbf{F}}_\varnothing$ the predicted one. We align their directions, weighting each token by the magnitude of its target residual:
\begin{equation}
\mathcal{L}_{\mathrm{res}}
=\frac{\sum_{t=1}^{N}\|\mathbf{R}_{k,t}\|\left(1-\cos(\mathbf{D}_{k,t},\mathbf{R}_{k,t})\right)}
{\sum_{t=1}^{N}\|\mathbf{R}_{k,t}\|}.
\label{eq:lres}
\end{equation}
Tokens where attribute $c_k$ departs most from the average edit dominate this loss, and tokens that all attributes change alike contribute little.
Each sample pairs $x$ with one attribute $c_k$, and its objective is
\begin{equation}
\mathcal{L}=\mathcal{L}_{\mathrm{edit}}+\mathcal{L}_{\varnothing}+\mathcal{L}_{\mathrm{res}}.
\label{eq:loss}
\end{equation}
The extra terms act only in training; at inference the features are still $f_\theta(x,c)$.

\subsection{From a transformation to a slider}
\label{sec:slider}

\begin{figure}[t]
    \centering
    \includegraphics[width=0.85\linewidth]{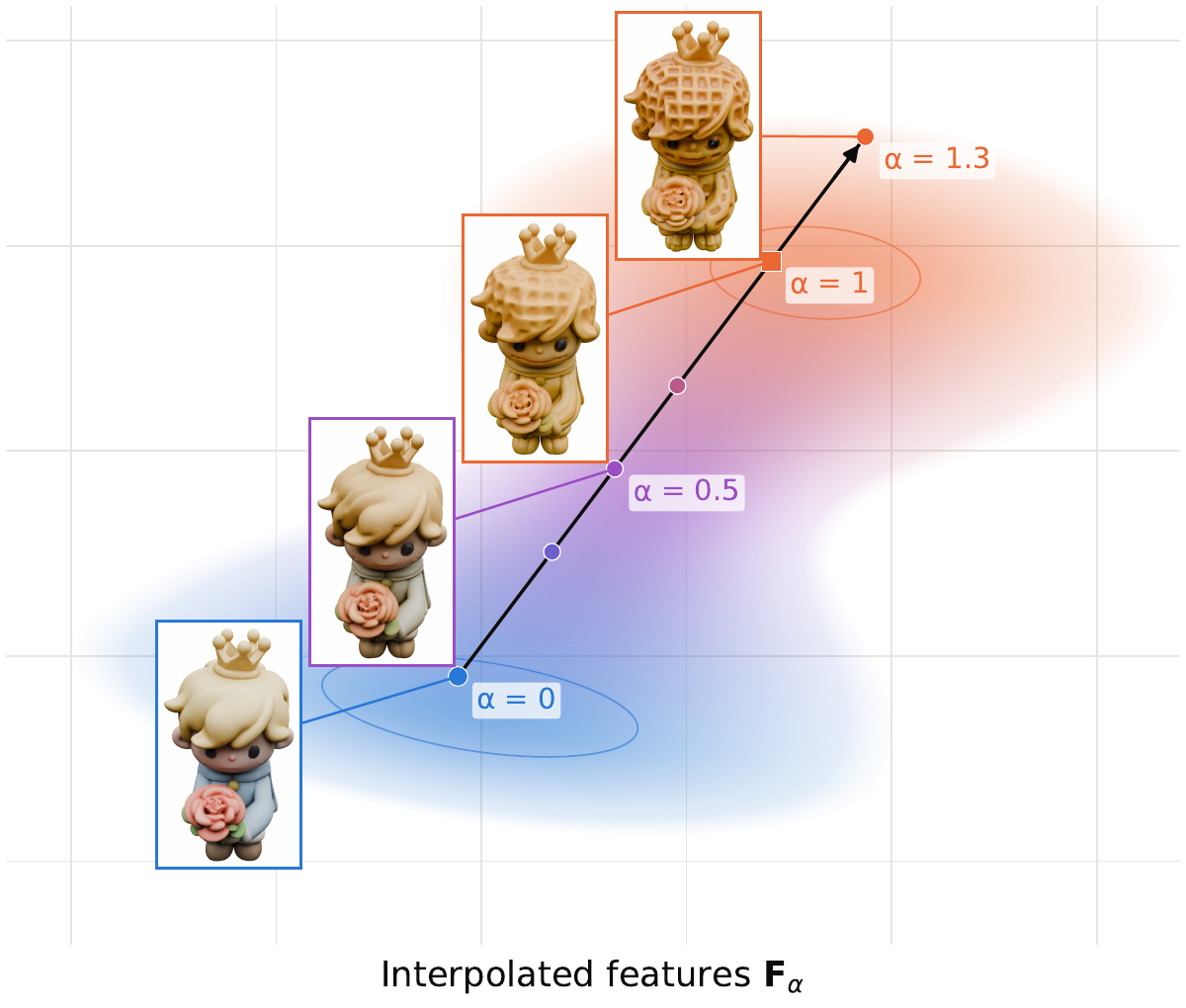}
    \caption{\textbf{Feature interpolation in the encoder feature space.} PCA projection of DINOv3 features. Blue: features $E(x)$ of input images; orange: features $E(y)$ of the same images edited by the 2D editor. The text-conditioned encoder sees only $x$, yet maps its features (circle) to $\mathbf{F}_1=f_\theta(x,c)$ (square), inside the distribution of edited images. The interpolated features $\mathbf{F}_\alpha$ (\cref{eq:lin}) move from one distribution to the other as $\alpha$ increases.}
    \vspace{-5mm}
    \label{fig:feature_steer}
\end{figure}

The frozen encoder and the text-conditioned encoder of \cref{sec:transform} give two descriptions of the same image: its original features and the features it would have with an attribute $c$,
\begin{equation}
\mathbf{F}_0=E(x),\qquad \mathbf{F}_1=f_\theta(x,c).
\end{equation}
A slider needs the states in between. We obtain them by interpolating the endpoints with a single scalar $\alpha$. Here we interpolate the features themselves, which lets us verify the intermediate states without any generator; for 3D assets, \ourmethod instead interpolates the cross-attention outputs inside the generator (\cref{sec:slider3d}).

\minisection{Feature interpolation.}
The simplest rule interpolates the two endpoints directly:
\begin{equation}
\mathbf{F}_\alpha=(1-\alpha)\,\mathbf{F}_0+\alpha\,\mathbf{F}_1,\qquad \alpha\in[0,\alpha_{\max}].
\label{eq:lin}
\end{equation}
Values $\alpha\le 1$ interpolate between the two endpoints, and values $\alpha>1$ continue in the same direction beyond the transformed features. The gates $g_l$ of \cref{eq:adapter} would also allow setting the strength. Each gate enters through $\tanh$, so the weight of every adapter saturates at 1. The edit therefore cannot be pushed beyond the transformed features, whereas \cref{eq:lin} extends linearly to $\alpha>1$. we use $\alpha_{\max}=1.3$ (\supp, \cref{sec:appendix_protocol}).

\minisection{Validity of intermediate features.}
Training constrains only the endpoints, so nothing guarantees that $\mathbf{F}_\alpha$ is meaningful for $\alpha\notin\{0,1\}$. In feature space (\cref{fig:feature_steer}), the transformed
features $f_\theta(x,c)$ leave the distribution of the original features and fall within that of images that were actually edited, and $\mathbf{F}_\alpha$ connects the two distributions as $\alpha$ increases. In pixel space, we decode
$\mathbf{F}_\alpha$ with a representation autoencoder
(RAE)~\cite{zheng2026rae}, without any 3D generator
(\supp, \cref{sec:appendix_rae}). The decoded images preserve the identity, shape, and pose of the input while the attribute appears gradually, and the sweeps are monotonic and smooth under the 2D slider metrics of \cref{tab:metrics}. The intermediate features therefore remain meaningful image representations, and the
encoder alone already yields a slider for images.

\subsection{Sliders for 3D assets}
\label{sec:slider3d}

\begin{figure*}[t]
    \centering
    \includegraphics[width=0.99\linewidth]{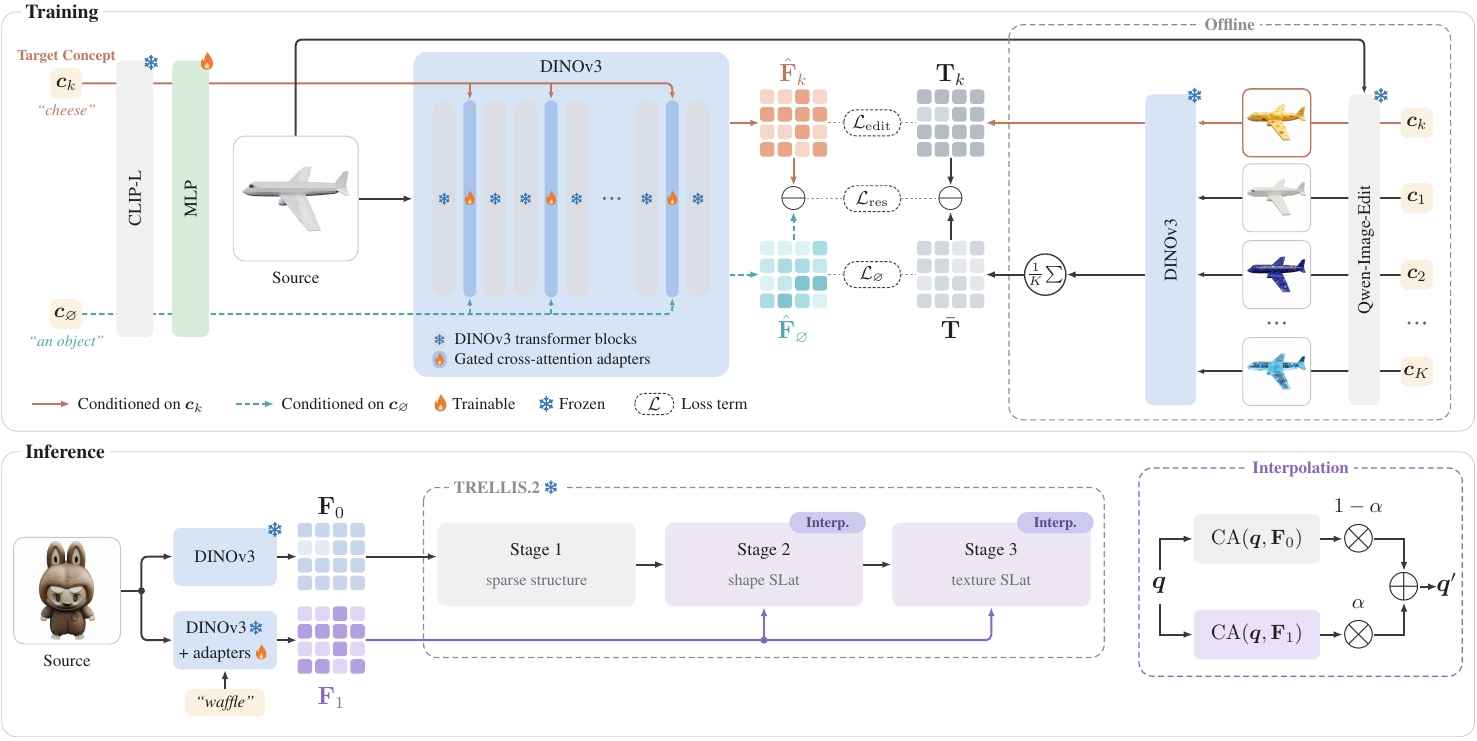}
    \vspace{-2mm}
    \caption{\textbf{\ourmethod for 3D assets.} 
    \emph{Top:} Training. Our framework encodes the conditioning view of an asset via a frozen DINOv3 augmented with gated cross-attention adapters, conditioned on a text prompt embedded by a frozen CLIP-L and a trainable MLP. The model is trained on offline Qwen-Image-Edit edits of the conditioning view, supervised by three loss terms \(\mathcal{L}_{\mathrm{edit}}\), \(\mathcal{L}_\varnothing\) and \(\mathcal{L}_{\mathrm{res}}\) (\cref{sec:transform}).
    \emph{Bottom:} Inference. The input image is a rendered view of the source asset, whose mesh provides the fixed sparse structure; when only an image is available, the structure can instead be generated by the first stage of TRELLIS.2.
}
    \label{fig:steerslider}
    \vspace{-5mm}
\end{figure*}

We now use the transformed features to control a 3D generator (\cref{fig:steerslider}). We instantiate $E$ with DINOv3, the encoder TRELLIS.2 is conditioned on, and train $f_\theta$ as in \cref{sec:transform}. Since $f_\theta(x,c)$ has the same token layout as $E(x)$, the generator accepts it without any change to its weights. Given the conditioning image $x$ of an asset and a prompt $c$, we compute $\mathbf{F}_0=E(x)$ and $\mathbf{F}_1=f_\theta(x,c)$ once and generate every slider position from this pair.

\minisection{Steered stages.}
The three stages of \cref{eq:trellis2} play different roles, and we only steer the last two:
\begin{equation}
\begin{aligned}
\mathcal{S} &\sim p_{\psi_s}(\mathcal{S}\mid\mathbf{F}_0),\\
\mathbf{z}_g &\sim p_{\psi_g}(\mathbf{z}_g\mid\mathcal{S},\mathbf{F}_0,\mathbf{F}_1;\alpha),\\
\mathbf{z}_m &\sim p_{\psi_m}(\mathbf{z}_m\mid\mathbf{z}_g,\mathcal{S},\mathbf{F}_0,\mathbf{F}_1;\alpha).
\end{aligned}
\label{eq:slider3d}
\end{equation}
The sparse structure $\mathcal{S}$ is generated from the original features alone and shared by all values of $\alpha$. When the source asset is available, as in all our experiments, we instead encode $\mathcal{S}$ from it with the shape VAE encoder of TRELLIS.2, which preserves its structure. Every slider position therefore occupies the same voxels, which helps preserve the identity of the asset and ties neighboring positions to each other. The attribute enters through the geometry and material latents, so it can alter surface detail and appearance within this fixed structure. The initial noise of the second and third stages is also shared by all values of $\alpha$ and the sampler is deterministic, so the asset is a deterministic function of $\alpha$ and, in practice, changes gradually with it.

\minisection{Attention interpolation.}
We can construct a 3D slider by replacing $E(x)$ with the interpolated
features $\mathbf{F}_\alpha$ from \cref{eq:lin}. Alternatively, since
TRELLIS.2 accesses conditioning features only through cross-attention,
we can interpolate the endpoint attention outputs within each layer
of stages two and three, where $\mathrm{CA}(\mathbf{q},\mathbf{F})$
uses latent tokens $\mathbf{q}$ as queries and $\mathbf{F}$ as keys
and values.
Following MorphAny3D~\cite{sun2026morphany3d}, we compute
\begin{equation}
\mathcal{M}(\mathbf{q};\mathbf{F}_0,\mathbf{F}_1,\alpha)
=(1-\alpha)\,\mathrm{CA}(\mathbf{q},\mathbf{F}_0)+\alpha\,\mathrm{CA}(\mathbf{q},\mathbf{F}_1).
\label{eq:morph}
\end{equation}
Each endpoint is attended to separately, and $\alpha$ weights the resulting outputs, rather than acting through a single attention map shared by both endpoints.
The two approaches coincide at $\alpha=0$ and $\alpha=1$, where the generator is conditioned on the original and on the transformed features, respectively. For $\alpha>1$, both approaches extrapolate beyond the transformed features, giving the original conditioning a negative weight.
\ourmethod uses attention interpolation for 3D assets; \cref{tab:abl_components} (\supp) compares it with feature interpolation.
\vspace{-5mm}
\paragraph{Part-level slider.} In many editing scenarios, the desired change is confined to a single part (e.g., the cap of a character), leaving the rest of the asset untouched. We extract a 3D mask of the target part via a dual-segmentation strategy. Specifically, P3-SAM~\cite{ma2026p} splits the mesh into 3D parts, while SAM~3~\cite{carion2026sam} segments the target part specified by a text prompt within a rendered view. By projecting every 3D part into this view using a z-buffer, we select the parts whose visible pixels fall inside the 2D mask. For a part that is only partially covered by the mask, we split it per surface sample. This dual approach ensures that the 2D mask determines \emph{which} part to edit, while the 3D segmentation provides its full spatial extent, including occluded and back-facing regions. Finally, each voxel of the sparse structure \(\mathcal{S}\) inherits the label of its nearest surface sample, yielding a binary voxel mask \(\mathbf{m}\). Inside \(\mathbf{m}\) we take the latents generated at strength $\alpha$, and outside it those generated at $\alpha{=}0$, so the rest of the asset stays unchanged (\supp, \cref{sec:appendix_parts}).
\vspace{-5mm}

\section{SteerSet-3D}
\label{sec:dataset}

\dataset provides source--edited image pairs for training our
text-conditioned encoder and edited 3D reference assets used only
for evaluation. Its test split measures generalization to unseen
attributes at increasing semantic distances.

\minisection{Construction.}
We collect 1{,}589 material and appearance concepts from public
catalogs~\cite{ambientcg,polyhaven} and
MatSynth~\cite{vecchio2024matsynth}, comprising 823 root concepts
and 766 LLM-derived variants. Each concept specifies an appearance
or geometry edit.
We render 400 Alchemy3D-1M~\cite{li2026scaling} meshes from four
views at $512\times512$ and edit each view independently with
Qwen-Image-Edit~\cite{wu2025qwenimage}.
TRELLIS.2~\cite{xiang2025trellis2} lifts the edits to 3D, preserving
the source coarse structure while updating materials and, when
required, fine geometry. \ourmethod is trained exclusively on
the 2D pairs.

\minisection{Splits.}
We filter concepts by 2D edit fidelity, object preservation,
and 3D lift consistency, followed by manual inspection, which removes 95 concepts.
We then hold out 50 concepts as unseen, chosen to span a range of CLIP text similarities $s$ to the nearest training concept, from near paraphrases to distant concepts (\cref{sec:appendix_generalization}, \supp).
The training set contains the remaining 1{,}444 concepts, 182{,}128 edited objects,
and 728{,}512 view pairs.
Testing uses 100 concepts (50 seen and 50 unseen) and 20 additional objects disjoint from training.

\section{Experiments}

\subsection{Experimental Setup}

\minisection{Comparison methods.}
We train on the 1{,}444 training concepts of \dataset and evaluate on its test set. Since every method must generate a full sweep of strengths for each asset, we compare methods and ablations on the 50 seen concepts applied to 20 of the test objects; generalization is evaluated on all 100 concepts and 100 objects.
In the main paper, we compare against methods using the same inputs:
the 2D sliders FlowSlider~\cite{endo2026flowslider} and
Kontinuous Kontext~\cite{parihar2026kontinuous}, which we apply
to the conditioning view and lift to 3D with TRELLIS.2 at each strength. As for \ourmethod, the sparse structure is encoded from the source mesh and shared by all strengths.
We additionally evaluate MorphAny3D~\cite{sun2026morphany3d},
a 3D morphing method that supports continuous transitions, and the 3D editing method Nano3D~\cite{ye2025nano3d}. Both require
an edited target image.
We generate this target using Qwen-Image-Edit~\cite{wu2025qwenimage} and
describe the process in \cref{sec:appendix_reference} (\supp).

\minisection{Implementation details.}
We use DINOv3 ViT-L/16 as the visual encoder and CLIP ViT-L/14 as the text encoder.
The MLP \(\phi\) has two layers with ReLU activation, shared across all layers. We insert 12 gated cross-attention layers before every other block of DINOv3, yielding 58M trainable parameters.
We train the model for 40k steps with a batch size of 16 using the AdamW optimizer (learning rate \(4.2\times10^{-4}\), weight decay 0.01). 
We use TRELLIS.2-4B~\cite{xiang2025trellis2} as the 3D generator. The training process takes approximately 16 hours on a 64GB NVIDIA A100 GPU.

\minisection{Evaluation.}
We sweep $\alpha$ from the unedited asset ($\alpha{=}0$) to $1.3$
for \ourmethod and $1$ for Kontinuous Kontext in steps of $0.1$,
and to $6.5$ for FlowSlider in steps of $0.5$.
Strength scales differ across methods, so equal $\alpha$ values
are not directly comparable.
Following~\cite{endo2026flowslider,parihar2026kontinuous},
\emph{slider metrics} evaluate the full sweep for prompt direction
(CLIP-dir), monotonicity (Mono), and smoothness (Smooth).
Their 3D counterparts (ULIP-dir, Mono-3D, Smooth-3D) use
ULIP-2~\cite{xue2024ulip2scalablemultimodalpretraining} mesh embeddings,
except Smooth-3D, which uses Chamfer distance between adjacent strengths.
\emph{Edit metrics} evaluate target-prompt alignment (CLIP-T, ULIP-T)
and similarity to the concept's 3D reference (\cref{sec:dataset})
in appearance (LPIPS, DreamSim, C-Hist) and geometry (CD, ULIP-Ref).
For each method, every edit metric votes for its best-scoring strength;
we report results at the most-voted strength.
Image metrics average four rendered views.
Protocol and metric details appear in
\cref{sec:appendix_protocol,sec:appendix_metrics}.
Ablations and generalization experiments use a coarser strength grid
to reduce computation (\cref{sec:appendix_protocol}).

\subsection{Experimental Results}
\begin{figure*}[t]
    \centering
    \includegraphics[width=\linewidth]{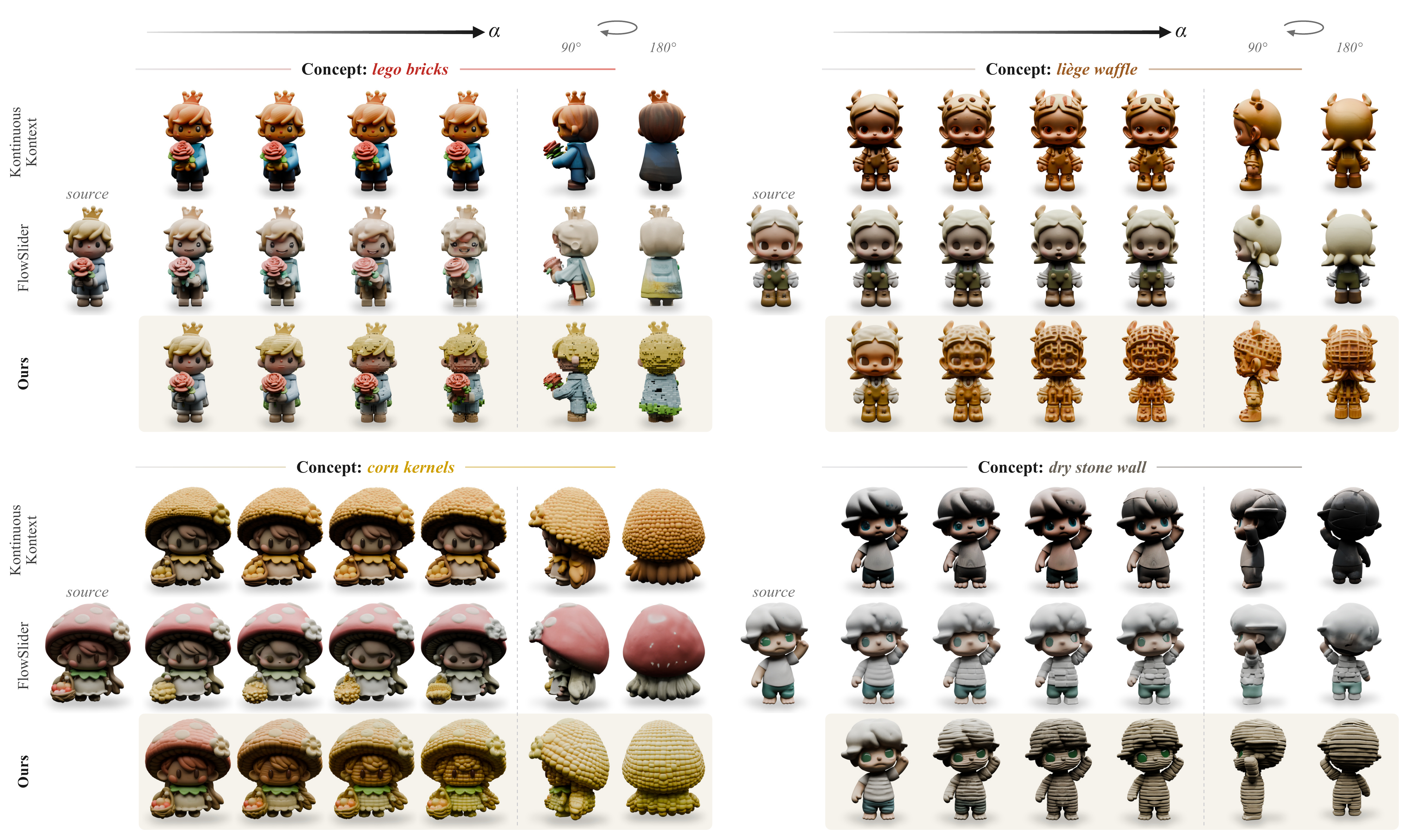}
    \vspace{-8mm}
    \caption{\textbf{Qualitative comparison} with text-driven sliders on four concepts. Each row shows a sweep of increasing strength $\alpha$ from the source asset. The last two columns show the result at the final strength from two other viewpoints, rotated by $90^\circ$ and $190^\circ$.}
    \label{fig:qualitative1}
    \vspace{-5mm}
\end{figure*}

\begin{figure*}[t]
    \centering
    \includegraphics[width=\linewidth]{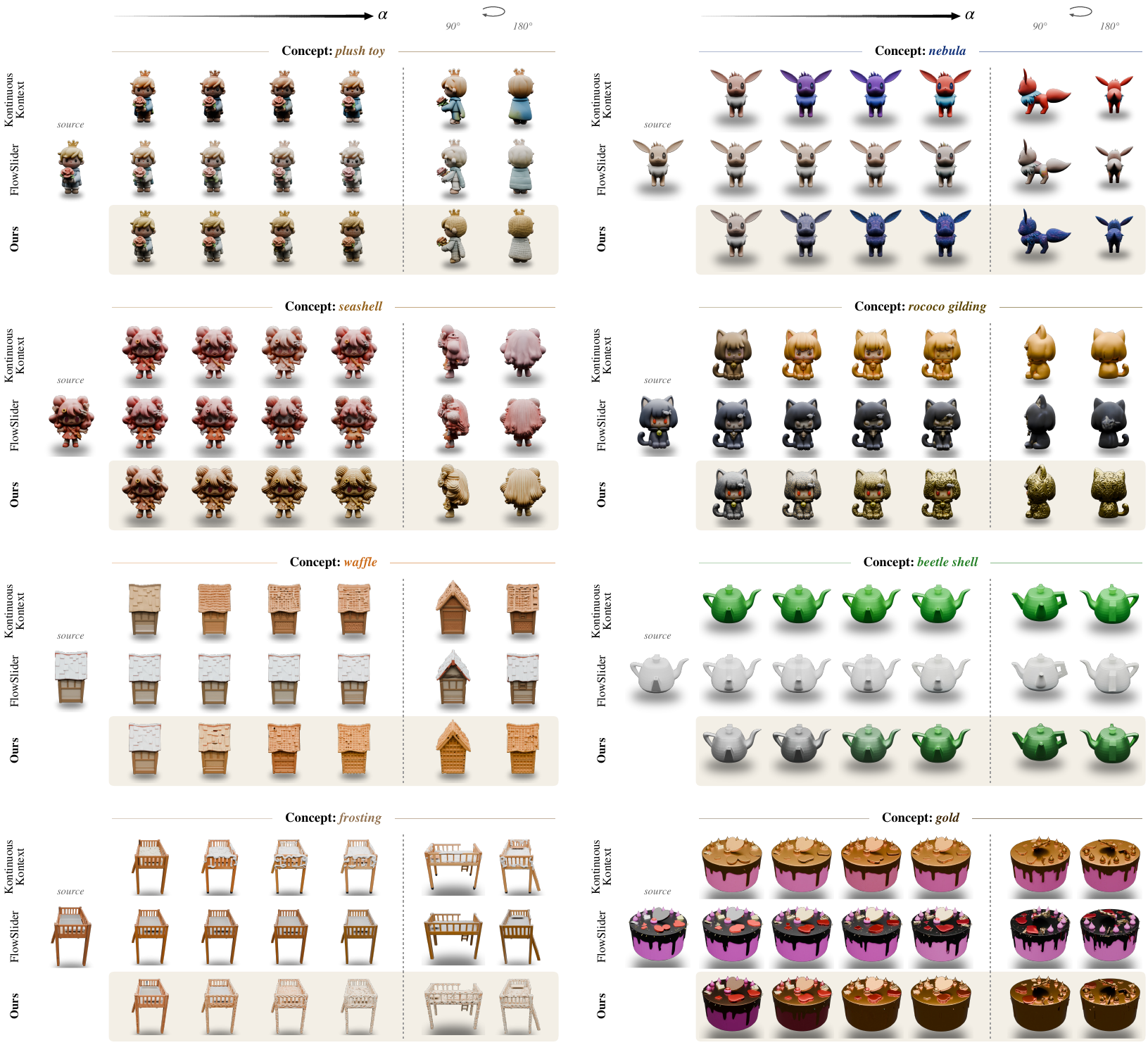}
    \caption{\textbf{Additional qualitative comparisons with text-driven sliders.} For each concept, every row shows a sweep of increasing strength \(\alpha\) from the source asset. The last two columns show the result at the final strength from two other viewpoints, rotated by \(90^\circ\) and \(180^\circ\).}
    \label{fig:qualitative3}
\end{figure*}

\begin{figure*}[t]
    \centering
    \includegraphics[width=\linewidth]{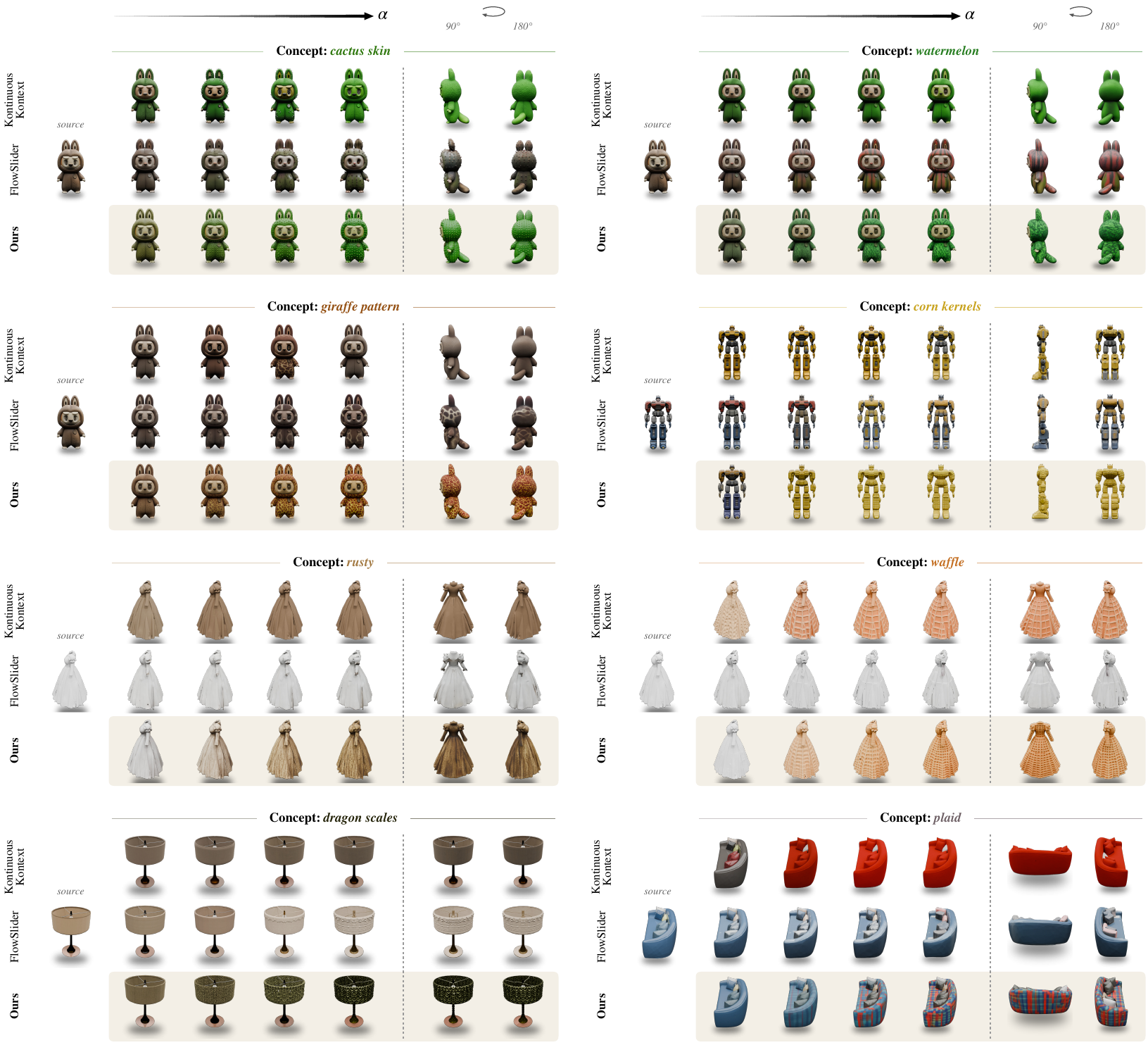}
    \caption{\textbf{Additional qualitative comparisons with text-driven sliders.} For each concept, every row shows a sweep of increasing strength \(\alpha\) from the source asset. The last two columns show the result at the final strength from two other viewpoints, rotated by \(90^\circ\) and \(180^\circ\).}
    \label{fig:qualitative4}
\end{figure*}

\minisection{Qualitative results.}
\cref{fig:qualitative1} compares the sweeps of the three methods. Kontinuous Kontext applies most of the change at the first strength and often recolors the object instead of expressing the concept (``lego bricks'', ``Li\`ege waffle''), while also altering its identity. FlowSlider stays closer to the source but barely expresses the concept, and washes out colors at high strengths. \ourmethod introduces the
concept progressively while preserving identity and pose, and changes surface geometry as well as appearance, such as the relief of the waffle grid. In a 2AFC user study with 25 participants against the two 2D sliders (\supp, \cref{sec:appendix_userstudy}), \ourmethod is preferred in 77.8\% of the comparisons. More comparisons are shown in \cref{fig:qualitative3,fig:qualitative4} (\supp).

\begin{figure}[t]
    \centering
    \includegraphics[width=\linewidth]{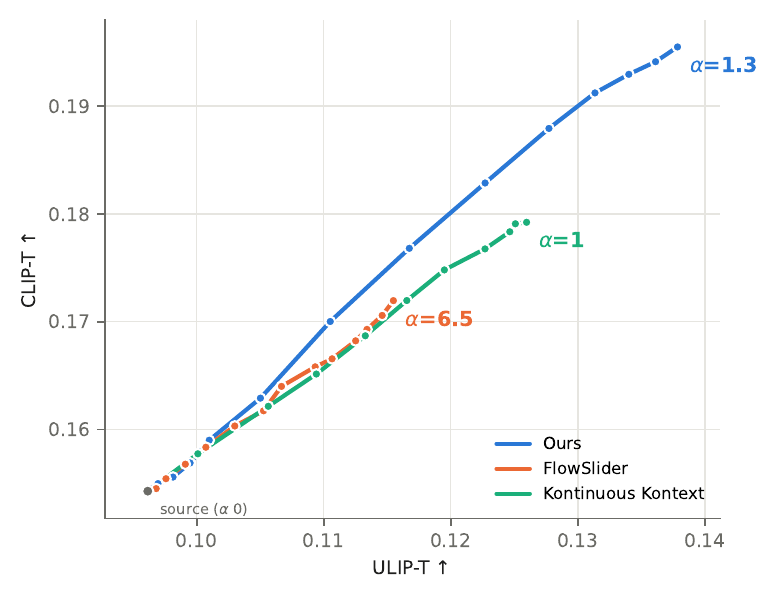}
    \vspace{-8mm}
    \caption{\textbf{Edit trajectories} on the 50 seen concepts and 20 test objects. Each point is the mean CLIP-T (image) and ULIP-T (3D) alignment with the target prompt at one slider strength, starting from the unsteered source ($\alpha{=}0$). Labels mark the strength used for each method in \cref{tab:compare_runs}.}
    \label{fig:compare_trajectories}
\end{figure}

\minisection{Quantitative Results.}
\cref{tab:compare_runs} compares \ourmethod with text-driven sliders on the 50 seen concepts and 20 test objects.
\ourmethod achieves the best score on every metric, with Kontinuous Kontext second throughout.
The largest gains are in slider behavior: compared with Kontinuous Kontext, \ourmethod reduces Smooth by $2.2\times$ and Smooth-3D by $3.3\times$, and raises Mono and Mono-3D by 27\%, indicating that the edit grows steadily with $\alpha$ without abrupt jumps.
Its edits also follow the concept direction more closely (+20\% CLIP-dir, +25\% ULIP-dir).
At the selected strength, \ourmethod better matches the target prompt (+8.9\% CLIP-T, +10\% ULIP-T) and lies closer to the reference asset in both appearance (DreamSim $-20\%$, C-Hist $-14\%$) and geometry (CD, ULIP-Ref).
Since the 3D metrics improve at least as much as their 2D counterparts, the gains are not limited to the renders but are reflected in the generated assets themselves.
\cref{fig:compare_trajectories} traces CLIP-T and ULIP-T along the whole sweep of each method. The three methods are on par up to $\alpha=0.4$. Beyond it, the curve of \ourmethod lies above both baselines, and it extends further, reaching a closer alignment with the target prompt at the end of its sweep.

For completeness, \cref{tab:compare_runs_ref} adds MorphAny3D and Nano3D, which require the edited target image as input. Although they are closer to the reference asset, \ourmethod, using only text, attains the highest ULIP-T, ties MorphAny3D for the highest CLIP-T, and ranks second on Mono, CLIP-dir, Smooth-3D, Mono-3D and ULIP-dir.

\begin{table}[t]
\centering
\caption{\textbf{Comparison with text-driven sliders} on 50 seen concepts
and 20 test objects. Edit metrics use each method's most-voted $\alpha$;
slider metrics use the full sweep. Bold: best; underline: second best.}
\vspace{-3mm}
\label{tab:compare_runs}
\small
\begin{tabular}{@{}lccc@{}}
\toprule
 & Ours & FlowSlider & Kontinuous Kontext \\
 & ($\alpha=1.3$) & ($\alpha=6.5$) & ($\alpha=0.9$) \\
\midrule
CLIP-T $\uparrow$ & \textbf{0.195} & 0.172 & \underline{0.179} \\
LPIPS $\downarrow$ & \textbf{0.123} & 0.161 & \underline{0.136} \\
DreamSim $\downarrow$ & \textbf{0.205} & 0.325 & \underline{0.257} \\
C-Hist $\downarrow$ & \textbf{0.588} & 0.764 & \underline{0.682} \\
\midrule
ULIP-T $\uparrow$ & \textbf{0.138} & 0.115 & \underline{0.125} \\
CD ($\times 10^{-3}$) $\downarrow$ & \textbf{3.604} & 4.115 & \underline{3.796} \\
ULIP-Ref $\uparrow$ & \textbf{0.858} & 0.774 & \underline{0.816} \\
\midrule
Mono $\uparrow$ & \textbf{0.553} & 0.402 & \underline{0.436} \\
Smooth $\downarrow$ & \textbf{0.601} & 1.560 & \underline{1.328} \\
CLIP-dir $\uparrow$ & \textbf{0.049} & 0.026 & \underline{0.041} \\
\midrule
Smooth-3D $\downarrow$ & \textbf{0.340} & 1.274 & \underline{1.111} \\
Mono-3D $\uparrow$ & \textbf{0.560} & 0.404 & \underline{0.441} \\
ULIP-dir $\uparrow$ & \textbf{0.045} & 0.023 & \underline{0.036} \\
\bottomrule
\end{tabular}
\vspace{-2mm}
\end{table}

\minisection{Generalization to unseen concepts.}
Since \ourmethod encodes attributes with a frozen text encoder rather than learning a parameter per concept, it accepts any prompt, including concepts never seen in training. \cref{tab:compare_unseen} reports the metrics on the 50 unseen concepts and 20 objects. \ourmethod maintains the lead: compared with Kontinuous Kontext, it reduces Smooth by $2.0\times$ and Smooth-3D by $3.5\times$.
Since held-out concepts may share words with training concepts
(\eg, \emph{Carrara marble} and \emph{marble}), we also retrain
on a word-disjoint split (\supp, \cref{sec:appendix_wordsplit}):
seen and unseen CLIP-T and ULIP-T improve together from their untrained
levels, so the gain cannot come from shared training words.

\begin{table}[t]
\centering
\caption{\textbf{Comparison with text-driven sliders} on 50 unseen concepts and 20 test objects. Edit metrics use each method's most-voted $\alpha$; slider metrics over its whole sweep. Best in bold, second underlined.}
\label{tab:compare_unseen}
\small
\setlength{\tabcolsep}{3pt}
\begin{tabular}{lccc}
\toprule
 & Ours & FlowSlider & Kontinuous Kontext \\
 & ($\alpha=1.3$) & ($\alpha=6.5$) & ($\alpha=1$) \\
\midrule
CLIP-T $\uparrow$ & \textbf{0.193} & 0.167 & \underline{0.177} \\
LPIPS-Ref $\downarrow$ & \underline{0.151} & 0.173 & \textbf{0.148} \\
DreamSim-Ref $\downarrow$ & \underline{0.285} & 0.345 & \textbf{0.276} \\
C-Hist-Ref $\downarrow$ & \textbf{0.712} & 0.787 & \underline{0.716} \\
\midrule
ULIP-T $\uparrow$ & \textbf{0.135} & 0.110 & \underline{0.129} \\
CD-Ref ($\times 10^{-3}$) $\downarrow$ & \textbf{3.775} & 4.154 & \underline{3.859} \\
ULIP-Ref $\uparrow$ & \textbf{0.823} & 0.763 & \underline{0.808} \\
\midrule
Mono $\uparrow$ & \textbf{0.575} & 0.411 & \underline{0.456} \\
Smooth $\downarrow$ & \textbf{0.527} & 1.609 & \underline{1.056} \\
CLIP-dir $\uparrow$ & \textbf{0.052} & \underline{0.030} & \textbf{0.052} \\
\midrule
Smooth-3D $\downarrow$ & \textbf{0.356} & 1.443 & \underline{1.230} \\
Mono-3D $\uparrow$ & \textbf{0.567} & 0.416 & \underline{0.482} \\
ULIP-dir $\uparrow$ & \underline{0.048} & 0.026 & \textbf{0.049} \\
\bottomrule
\end{tabular}
\end{table}

\subsection{Ablations}

\minisection{Impact of each loss.}
\cref{tab:ablation_losses} starts from $\mathcal{L}_{\mathrm{edit}}$ alone and adds the two auxiliary losses. $\mathcal{L}_{\mathrm{res}}$ makes the edit attribute-specific: the change follows the prompt more closely (CLIP-dir $0.053\rightarrow0.061$) and the result is closer to the reference. Used alone, however, it makes the 3D sweep less smooth, because the neutral prediction it measures the residual against is not supervised. $\mathcal{L}_{\varnothing}$ supervises that prediction. It has no effect by itself, but with $\mathcal{L}_{\mathrm{res}}$ it restores the baseline's 3D smoothness while keeping the edit gains.

\begin{table}[t]
\centering
\caption{\textbf{Loss ablation} (50 seen concepts, 20 test objects; edit
metrics at $\alpha{=}1.3$). Best in bold. Full table in \supp.}
\vspace{-3mm}
\label{tab:ablation_losses}
\small
\setlength{\tabcolsep}{4pt}
\begin{tabular}{@{}lcccc@{}}
\toprule
 & $\mathcal{L}_{\mathrm{edit}}$ only & w/o $\mathcal{L}_{\varnothing}$ & w/o $\mathcal{L}_{\mathrm{res}}$ & \ourmethod \\
\midrule
DreamSim $\downarrow$  & 0.215 & 0.206 & 0.215 & \textbf{0.205} \\
ULIP-T $\uparrow$      & 0.132 & \textbf{0.138} & 0.133 & \textbf{0.138} \\
CLIP-dir $\uparrow$    & 0.053 & \textbf{0.061} & 0.053 & \textbf{0.061} \\
ULIP-dir $\uparrow$    & 0.046 & \textbf{0.054} & 0.047 & \textbf{0.054} \\
Smooth $\downarrow$    & \textbf{0.453} & 0.486 & \textbf{0.453} & 0.505 \\
Smooth-3D $\downarrow$ & 0.324 & 0.350 & \textbf{0.323} & \textbf{0.323} \\
\bottomrule
\end{tabular}
\vspace{-5mm}
\end{table}

\minisection{Steering.}
We ablate adapter updates and interpolation rules
(\supp, \cref{tab:abl_components}).
Replacing learned updates with norm-matched random directions
still changes the asset but weakens attribute alignment
(CLIP-dir $0.011$ vs.\ $0.061$) and reference similarity
(DreamSim $0.481$ vs.\ $0.205$).
Feature interpolation (\cref{eq:lin}) and attention interpolation
(\cref{eq:morph}) achieve comparable edit quality, with all edit
metrics within 1\%. Feature interpolation yields smoother renders
(Smooth $0.460$ vs.\ $0.505$), while attention interpolation yields
smoother meshes (Smooth-3D $0.323$ vs.\ $0.358$).
We adopt attention interpolation for its greater 3D smoothness.

\minisection{Number of adapter layers.}
Inserting an adapter before every block of DINOv3 (24), every fourth (6), or every eighth (3) instead of every other block (12) changes little (\supp, \cref{tab:ablation_adapter_layers}): DreamSim goes from $0.208$ with 3 layers to $0.202$ with 24. We keep 12, which gives the smoothest 3D sweeps at half the trainable parameters of 24.

\minisection{Text encoder.}
We compare the frozen CLIP text encoder $\tau$ that embeds the attribute prompt against alternative text encoders (\supp, \cref{sec:appendix_ablations}).

\minisection{Limitations.}
The slider does not act on the first stage of TRELLIS.2, so the sparse structure is fixed: edits are confined to surface detail and appearance, and the silhouette of the object cannot change. The supervision comes entirely from a 2D editor, so \ourmethod inherits its biases and cannot learn concepts it fails to render, and a sweep can still alter details
unrelated to the attribute, such as a facial expression. Failure cases are shown in \cref{sec:appendix_failures} (\supp). %The response is not uniform in $\alpha$: below $\alpha\approx0.5$ the asset changes little, and most of the change occurs between 0.5 and 1.3. Reparameterizing $\alpha$ could make the control more even. Finally, on unseen concepts the outputs move further from the reference assets, and all concepts are materials and appearances; extending the training set to stylistic and shape attributes is a natural next step.

\section{Conclusions}
We presented \ourmethod, the first semantic slider for 3D assets. It builds on the observation that the features of a frozen vision encoder can be
steered by text beyond what the image contains: a text-conditioned encoder predicts the features an image would have with an attribute it does not
show. Training it requires only pairs of source and edited images from a 2D editor, and no 3D data. Interpolating the cross-attention outputs for the original and the transformed features
inside a frozen image-to-3D generator, over a shared structure, turns this prediction into a control that is specified by text, continuous in a single
scalar, and 3D-consistent. On our proposed benchmark, \dataset, \ourmethod yields smoother and more monotonic sweeps than 2D sliders lifted to 3D, and
it generalizes beyond the concepts seen in training.

%\clearpage

\section*{Acknowledgments}
We acknowledge the EuroHPC Joint Undertaking for awarding us access to Leonardo at CINECA, Italy, under project EHPC-AIF-2026SC01-004.
We acknowledge Grant PID2025-175937NB-I00 and Grant AIA2025-163919-C52 funded by MICIU/AEI/10.13039/501100011033 and the European Union's Horizon Europe research and innovation programme under grant agreement number 101214398 (ELLIOT).
Yiping Han acknowledges the Chinese Scholarship Council (CSC) grant No.202504910071.
Andrea Rigo acknowledges travel support from ELIAS (GA no 101120237).
Serkan Sulun acknowledges funding from the Ramon Llull-AIRA Postdoctoral Programme (fellowship RLA-CVC-02), co-funded by the European Union's Horizon Europe research and innovation programme under the Marie Skłodowska-Curie COFUND grant agreement No 101126667 (HORIZON-MSCA-2022-COFUND-01).

{
    \small
    \bibliographystyle{ieeenat_fullname}
    \bibliography{main}
}

\clearpage
\setcounter{page}{1}
\maketitlesupplementary

% References cited only in the supplementary material. The supplementary is
% submitted separately from the main paper, so these are given as footnotes.
\newcommand{\fnDINOv}{\footnote{M.~Oquab \etal DINOv2: Learning Robust Visual Features without Supervision. \emph{TMLR}, 2024.}}
\newcommand{\fnDreamSim}{\footnote{S.~Fu \etal DreamSim: Learning New Dimensions of Human Visual Similarity using Synthetic Data. \emph{NeurIPS}, 2023.}}
\newcommand{\fnLPIPS}{\footnote{R.~Zhang \etal The Unreasonable Effectiveness of Deep Features as a Perceptual Metric. \emph{CVPR}, 2018.}}

\noindent This supplementary material is organized as follows:
\begin{itemize}[leftmargin=*, itemsep=0pt, topsep=2pt]
    \item \cref{sec:appendix_rae}: Decoding steered features to 2D images.
    \item \cref{sec:appendix_reference}: Comparison with reference-based methods.
    \item \cref{sec:appendix_wordsplit}: Generalization with a word-disjoint split.
    \item \cref{sec:appendix_protocol,sec:appendix_metrics}: Evaluation protocol and metrics.
    \item \cref{sec:appendix_userstudy}: User study.
    \item \cref{sec:appendix_ablations}: Full ablation tables.
    \item \cref{sec:appendix_generalization}: Generalization to unseen concepts.
    \item \cref{sec:appendix_parts}: Part-based slider.
    \item \cref{sec:appendix_failures}: Failure cases.
    \item \cref{sec:appendix_combos}: Combining concepts.
\end{itemize}

\section{Decoding Steered Features to Images}
\label{sec:appendix_rae}
Standard latent generative models rely on VAE encoders, which are constrained by low-dimensional latent spaces and weak semantic representations. A Representation Autoencoder (RAE)~\cite{zheng2026rae} addresses this by replacing the VAE with a frozen, pretrained representation encoder (\eg, DINOv2\fnDINOv{}) paired with a trained decoder. Because the decoder maps these semantic features directly back to pixels without relying on a task-specific generator, it allows us to inspect the encoded content: if the features decode into plausible images, they remain valid image representations. Since RAE provides decoders for DINOv2 but not for DINOv3~\cite{simeoni2025dinov3} (the backbone of our 3D model), we conduct the 2D experiment by training the same text-conditioned encoder on DINOv2-B with registers, with an adapter before each of its 12 blocks. The model is trained on 1444 concepts for 55k steps (batch 16, learning rate \(4.2\times10^{-4}\)). We decode with the frozen RAE ViT-XL decoder for DINOv2-B at \(512\times512\), which maps the \(32\times32\) patch tokens to pixels. Since no 3D generator is involved, there is no cross-attention to interpolate. We instead control the strength by scaling the adapter gates, \(\mathbf{F}_\alpha = f_\theta(x, c;\,\omega{=}\alpha)\). When \(\alpha{=}0\), the model decodes the frozen input features, which corresponds to its RAE reconstruction.

\begin{figure*}[p]
\begin{minipage}[t][\textheight][t]{\linewidth}
    \centering
    \includegraphics[width=\linewidth]{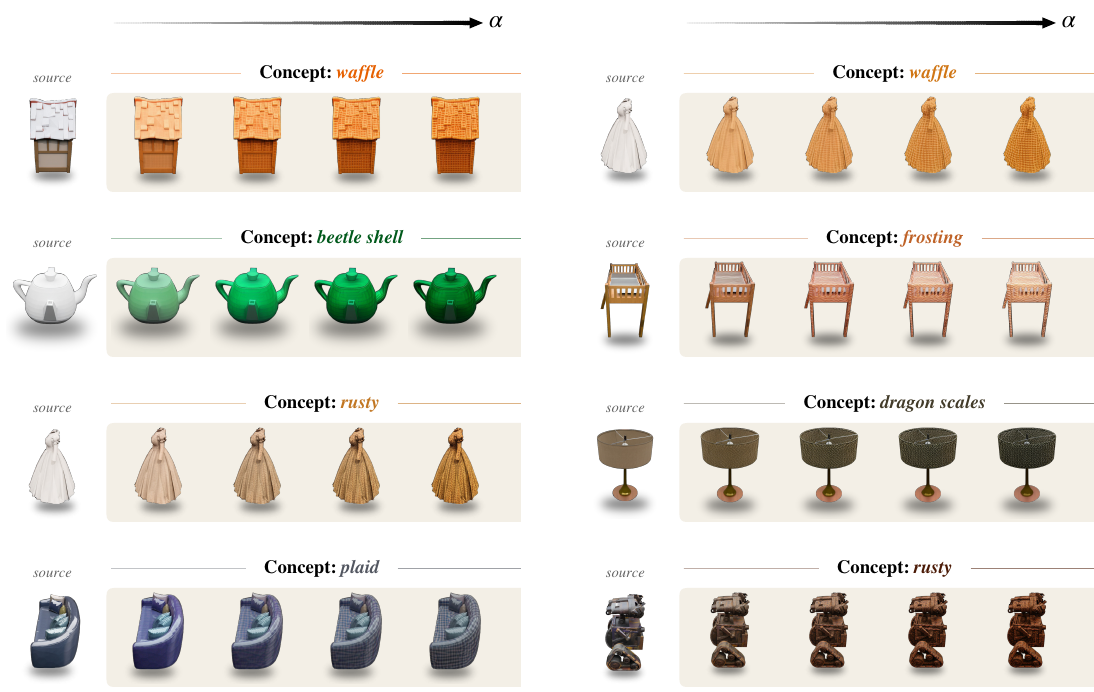}
    \caption{\textbf{Our slider transfers to 2D images.} We steer the DINOv2 features of a single image, and the edited features are decoded back to pixels by RAE.}
    \label{fig:rae2dresults}
    \vfill
    {\captionsetup{type=table}%
    \renewenvironment{table*}[1][]{}{}%
    \begin{table*}[t]
\centering
\caption{\textbf{Comparison including reference-based methods} on the 50 seen concepts and 20 test objects. MorphAny3D$^\dagger$ and Nano3D$^\dagger$ require the edited target image as input, while the other methods use only the text prompt. Edit metrics at each method's alpha (the alpha best on the most edit metrics); slider metrics over its whole sweep. Best in bold, second underlined.}
\label{tab:compare_runs_ref}
\small
\begin{tabular}{@{}lccccc@{}}
\toprule
 & Ours & FlowSlider & Kontinuous Kontext & MorphAny3D$^\dagger$ & Nano3D$^\dagger$ \\
 & ($\alpha=1.3$) & ($\alpha=6.5$) & ($\alpha=0.9$) & ($\alpha=1$) & ($\alpha=1$) \\
\midrule
CLIP-T $\uparrow$ & \textbf{0.195} & 0.172 & 0.179 & \textbf{0.195} & \underline{0.184} \\
LPIPS $\downarrow$ & 0.123 & 0.161 & 0.136 & \textbf{0.101} & \underline{0.114} \\
DreamSim $\downarrow$ & 0.205 & 0.325 & 0.257 & \textbf{0.138} & \underline{0.173} \\
C-Hist $\downarrow$ & 0.588 & 0.764 & 0.682 & \textbf{0.478} & \underline{0.503} \\
\midrule
ULIP-T $\uparrow$ & \textbf{0.138} & 0.115 & 0.125 & \underline{0.136} & 0.130 \\
CD ($\times 10^{-3}$) $\downarrow$ & 3.604 & 4.115 & 3.796 & \underline{3.288} & \textbf{3.248} \\
ULIP-Ref $\uparrow$ & 0.858 & 0.774 & 0.816 & \textbf{0.888} & \underline{0.871} \\
\midrule
Mono $\uparrow$ & \underline{0.553} & 0.402 & 0.436 & \textbf{0.555} & 0.552 \\
Smooth $\downarrow$ & 0.601 & 1.560 & 1.328 & \textbf{0.477} & \underline{0.520} \\
CLIP-dir $\uparrow$ & \underline{0.049} & 0.026 & 0.041 & \textbf{0.058} & 0.036 \\
\midrule
Smooth-3D $\downarrow$ & \underline{0.340} & 1.274 & 1.111 & 0.381 & \textbf{0.247} \\
Mono-3D $\uparrow$ & \underline{0.560} & 0.404 & 0.441 & \textbf{0.566} & 0.553 \\
ULIP-dir $\uparrow$ & \underline{0.045} & 0.023 & 0.036 & \textbf{0.050} & 0.035 \\
\bottomrule
\end{tabular}
\end{table*}
}
\end{minipage}
\end{figure*}

\cref{fig:rae2dresults} shows the results on test set. The editing effect increases progressively with \(\alpha\) across all concepts: the teapot progressively turns into a deeper beetle-shell green, the sofa acquires an increasingly dense plaid pattern, and the lamp shade develops a dragon-scale texture. Importantly, the same concept transfers across object categories: \emph{waffle} is applied to both a house and a dress, while \emph{rusty} is applied to both a robot and a dress. In each case, the effect adapts to the object's geometry rather than appearing as a fixed overlay. These results suggest that the learned directions capture the semantic attributes, rather than encoding object-specific or representation-specific features.

% Fig. 5 and Tab. 5 share one page; the minipage spans \textheight so that the
% float page is full enough for cvpr.sty (\dblfloatpagefraction = 0.99).

\section{Comparison with Reference-Based Methods}
\label{sec:appendix_reference}
MorphAny3D and Nano3D require the edited target image to produce their outputs, so they are not directly comparable to text-driven sliders. For MorphAny3D~\cite{sun2026morphany3d}, we follow the official implementation and reproduce it on TRELLIS.2. It interpolates the cross-attention outputs of the conditioning view and the concept's edited view, and samples each sweep as a single sequence with Temporal-Fused Self-Attention to improve consistency between strengths. Nano3D~\cite{ye2025nano3d} integrates FlowEdit \cite{kulikov2025floweditinversionfreetextbasedediting} into the structure stage of TRELLIS for part-level addition and removal. We extend it to appearance edits by applying the same FlowEdit-based update to both the geometry and material latents, steering them toward the concept's edited view. Both use the strength sweep of the main paper, which for MorphAny3D stops at 1, the end of its supported range. For completeness, \cref{tab:compare_runs_ref} reports them alongside the methods of \cref{tab:compare_runs}.

\section{Generalization with a Word-Disjoint Split}
\label{sec:appendix_wordsplit}
\begin{figure*}[t]
    \centering
    \begin{minipage}[b]{0.36\linewidth}
        \centering
        \includegraphics[width=\linewidth]{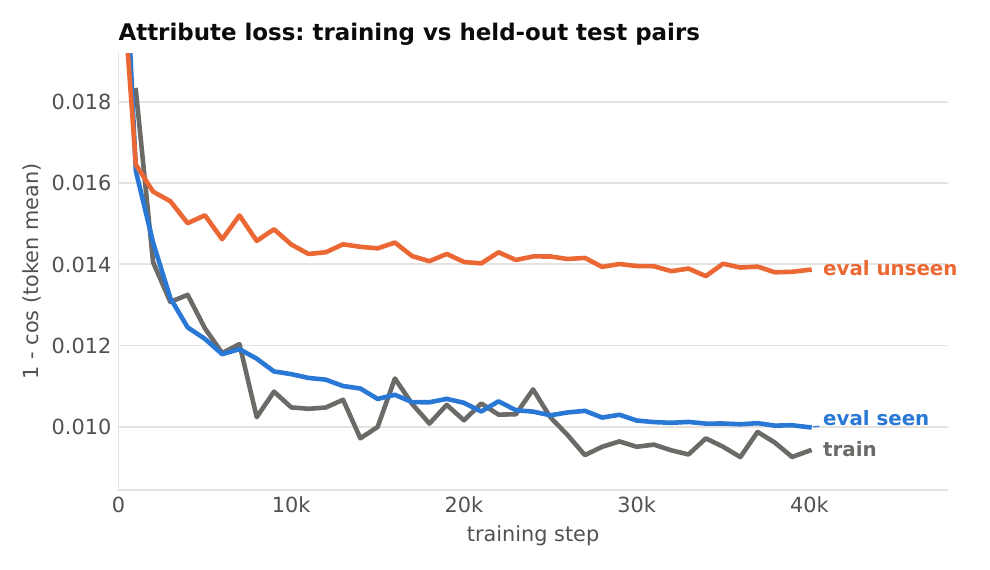}
    \end{minipage}\hfill
    \begin{minipage}[b]{0.62\linewidth}
        \centering
        \includegraphics[width=\linewidth]{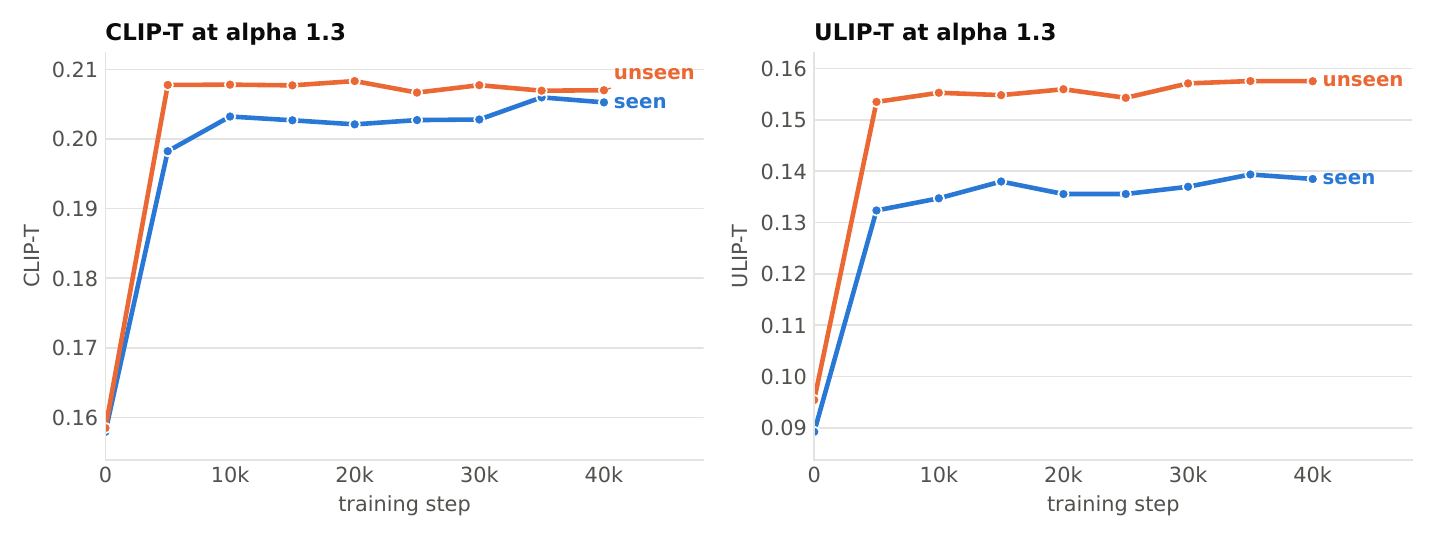}
    \end{minipage}
    \caption{\textbf{Generalization with a word-disjoint split}, where test and training concepts share no words. \emph{Left:} training loss and loss on held-out validation pairs of seen and unseen concepts. \emph{Right:} CLIP-T and ULIP-T at $\alpha{=}1.3$ on 10 seen and 10 unseen concepts over 10 test objects, from step 0 (before training) onward. Both losses and metrics improve on unseen concepts as well as on seen ones.}
    \label{fig:wordsplit}
\end{figure*}

Many concepts in \dataset are variations of one another, so an unseen concept can share words with a training concept (\eg, \emph{Carrara marble} at test time and \emph{marble} in training). The split of the main paper therefore does not rule out that some generalization comes from these shared words. For a stricter test, we build a word-disjoint split: we filter the concepts so that no word of a test concept appears in any training concept, and vice versa. For example, if \emph{marble} appears in a test concept, no training concept contains \emph{marble}. We retrain \ourmethod on the filtered training set of 1294 concepts and evaluate it on a test set of 10 seen and 10 unseen concepts, applied to 10 test objects. Every 5k training steps, starting from step 0, we record the training loss and the loss on held-out validation pairs of both seen and unseen concepts, and we generate the test assets at $\alpha{=}1.3$ to compute CLIP-T and ULIP-T (\cref{fig:wordsplit}). At step 0, both metrics are low for seen and unseen concepts alike, and both rise quickly in the first 5k steps and then plateau. The loss (\cref{fig:wordsplit}, left) shows the same trend: it starts high and decreases for both seen and unseen concepts. The loss on unseen concepts remains higher than on seen ones, whose loss follows the training loss, but it keeps decreasing during training. Since the string filtering guarantees that unseen concepts share no words with the training concepts, this improvement cannot come from reusing words seen in training, and shows that \ourmethod generalizes to new attributes.

\cref{fig:wordsplit_qual} shows sweeps of this model for eight unseen concepts of the word-disjoint split on one test object. Although none of these words appears in training, each sweep moves gradually from the source toward the named attribute. The edits change color and material, as for \emph{emerald} and \emph{marble}, and add surface patterns and fine geometric detail, as for \emph{octopus suckers}, \emph{broccoli}, and \emph{crumpet}.

\section{Evaluation Protocol}
\label{sec:appendix_protocol}
Each method generates every test asset at the strengths $\alpha\in\{0, 0.1, 0.2, \dots, \alpha_{\max}\}$, where $\alpha=0$ is the unedited asset. The upper end $\alpha_{\max}$ is set per method. Kontinuous Kontext is defined only up to a strength of 1, so its sweep stops there. For \ourmethod, we set $\alpha_{\max}=1.3$ by visual inspection. For FlowSlider, the largest suggested strength is 5, but we observe that it still produces meaningful edits up to 6.5, so we use our sweep with every strength multiplied by 5, up to this maximum. Slider metrics are computed over the whole sweep of each method. The comparison with reference-based methods (\cref{sec:appendix_reference}) uses the same sweep. To reduce cost, the ablations and the generalization study, which compare variants of \ourmethod only, use the coarser grid $\alpha\in\{0, 0.25, 0.5, 0.6, 0.7, \dots, 1.3\}$. Edit metrics are reported at one strength per method, selected by the same vote for all methods: each edit metric votes for the strength at which the method scores best on it, and we report the strength with the most votes. Each result is rendered from four views, and image metrics are averaged over views. Text-based metrics use the target prompt ``a/an $\langle$concept$\rangle$ object'' and the source prompt ``an object''.

\section{Evaluation Metrics}
\label{sec:appendix_metrics}
\cref{tab:metrics} summarizes the evaluation metrics. They fall into two groups. \emph{Slider metrics} evaluate the whole sweep of a method on one asset. \emph{Edit metrics} evaluate the asset at the single strength selected in \cref{sec:appendix_protocol}. Each metric is computed either on the four rendered views of the generated asset (2D metrics, averaged over views) or on the generated mesh itself (3D metrics). All metrics are averaged over test concepts and objects.

\minisection{Notation.}
Let $x_0$ be the unedited asset ($\alpha{=}0$) and $x_k$ the asset generated at the $k$-th strength of the sweep $0<\alpha_1<\dots<\alpha_K$. As in FlowSlider~\cite{endo2026flowslider}, $x_0$ is not part of the sweep and serves only as reference. We write $I_k$ for a rendered view of $x_k$ and $M_k$ for its mesh. $c_{\mathrm{tar}}$ and $c_{\mathrm{src}}$ are the target and source prompts (\cref{sec:appendix_protocol}). $f_I$ and $f_T$ are the $\ell_2$-normalized CLIP ViT-L/14~\cite{radford2021clip} image and text encoders, and $g_P$ and $g_T$ the $\ell_2$-normalized ULIP-2~\cite{xue2024ulip2scalablemultimodalpretraining} point-cloud and text encoders. $g_P$ takes 10{,}000 points sampled uniformly by area on the mesh surface, each with its position and base color, and we average its embedding over three independent point sets to reduce sampling noise.

\minisection{2D slider metrics.}
We follow the slider metrics of FlowSlider~\cite{endo2026flowslider}. \emph{CLIP-dir} measures whether the change of the renders follows the change from source to target prompt:
\begin{equation}
\text{CLIP-dir}=\frac{1}{K}\sum_{k=1}^{K}\frac{\langle\Delta_{\mathrm{img}}^{k},\,\Delta_{\mathrm{txt}}\rangle}{\|\Delta_{\mathrm{img}}^{k}\|\,\|\Delta_{\mathrm{txt}}\|},
\label{eq:clipdir}
\end{equation}
with $\Delta_{\mathrm{img}}^{k}=f_I(I_k)-f_I(I_0)$ and $\Delta_{\mathrm{txt}}=f_T(c_{\mathrm{tar}})-f_T(c_{\mathrm{src}})$, averaged over all edited strengths of the sweep.
\emph{Mono} is the fraction of consecutive strengths at which the edit both moves closer to the target prompt and further from the source:
\begin{equation}
\text{Mono}=\frac{1}{K-1}\sum_{k=1}^{K-1}\mathbf{1}\big[\,T(k{+}1)\geq T(k)\;\wedge\;D(k{+}1)\geq D(k)\,\big],
\end{equation}
with $T(k)=\langle f_I(I_k),f_T(c_{\mathrm{tar}})\rangle$ (CLIP-T) and $D(k)=d_{\mathrm{DS}}(I_0,I_k)$, the DreamSim\fnDreamSim{} distance to the unedited render. \emph{Smooth}, introduced by Kontinuous Kontext~\cite{parihar2026kontinuous} and used by FlowSlider with LPIPS, measures how far three consecutive results deviate from a straight path in perceptual space, via the normalized triangle deficit
\begin{gather}
\tilde\Delta_k=\frac{d(I_k,I_{k+1})+d(I_{k+1},I_{k+2})-d(I_k,I_{k+2})}{d(I_k,I_{k+2})},\\
\text{Smooth}=\max_{1\leq k\leq K-2}\tilde\Delta_k,
\label{eq:smooth}
\end{gather}
where $d$ is LPIPS\fnLPIPS{}. $\tilde\Delta_k=0$ when $I_{k+1}$ lies on the shortest path between its neighbors, and grows when the sweep jumps and comes back. Smooth is thus the worst triplet of each sweep, and is then averaged over sweeps. Neither FlowSlider~\cite{endo2026flowslider} nor Kontinuous Kontext~\cite{parihar2026kontinuous} specifies the degenerate case $d(I_k,I_{k+2})\to0$. We assign $\tilde\Delta_k=0$ to triplets whose results are nearly identical, with $d(I_k,I_{k+1}),\, d(I_{k+1},I_{k+2})\leq\epsilon=10^{-4}$, since the ratio is ill-defined there.

\minisection{3D slider metrics.}
The 3D slider metrics apply the same definitions to the meshes rather than to their renders, so that they measure the generated asset and not only its appearance from four viewpoints. \emph{ULIP-dir} uses \cref{eq:clipdir} with ULIP-2 in place of CLIP, \ie with $\Delta_{\mathrm{img}}^{k}=g_P(M_k)-g_P(M_0)$ and $\Delta_{\mathrm{txt}}=g_T(c_{\mathrm{tar}})-g_T(c_{\mathrm{src}})$.
\emph{Mono-3D} uses the definition of Mono with $T(k)=\langle g_P(M_k),g_T(c_{\mathrm{tar}})\rangle$ (ULIP-T) and $D(k)=1-\langle g_P(M_0),g_P(M_k)\rangle$, the ULIP-2 distance to the unedited mesh: a step counts as monotonic if the mesh moves no further from the target prompt and no closer to the unedited mesh. \emph{Smooth-3D} uses \cref{eq:smooth}, with the same aggregation and $\epsilon$, and with $d$ the Chamfer distance between the meshes $M_k$, $M_{k+1}$, $M_{k+2}$:
\begin{equation}
d_{\mathrm{CD}}(M,M')=\frac{1}{2}\Big(\frac{1}{|P|}\sum_{p\in P}\mathrm{dist}(p,M')+\frac{1}{|P'|}\sum_{q\in P'}\mathrm{dist}(q,M)\Big),
\label{eq:cd}
\end{equation}
where $P$ and $P'$ are 10{,}000 points sampled uniformly by area on the surfaces of $M$ and $M'$, and $\mathrm{dist}(p,M)$ is the unsigned Euclidean distance from $p$ to the nearest triangle of $M$. We found this point-to-surface distance more resistant to sampling noise than the point-to-point one. Meshes are compared in the $[-0.5,0.5]^3$ cube of TRELLIS~\cite{xiang2025trellis}, without normalization.

\minisection{Edit metrics.}
\emph{CLIP-T} and \emph{ULIP-T} are the cosine similarities between the target prompt and the renders (CLIP) or the mesh (ULIP-2). The remaining metrics compare the result with the 3D reference asset of \dataset, obtained by lifting the editor's output to 3D: \emph{LPIPS}\fnLPIPS{}, \emph{DreamSim}\fnDreamSim{}, and \emph{C-Hist}, a distance between the RGB color histograms, are computed between renders of the result and of the reference from the same views, while \emph{ULIP-Ref}, the cosine similarity of ULIP-2 embeddings, and \emph{CD} (\cref{eq:cd}) are computed between the two meshes.

\begin{table}[t]
\centering
\caption{\textbf{Evaluation metrics.} Slider metrics are computed over the sweep, edit metrics at one strength. Ref.: the 3D reference asset.}
\label{tab:metrics}
\small
\setlength{\tabcolsep}{3pt}
\resizebox{\linewidth}{!}{
\begin{tabular}{@{}l l l l@{}}
\toprule
 & Metric & Measures & Computed on \\
\midrule
\multirow{6}{*}{\rotatebox{90}{Slider}}
 & CLIP-dir$\uparrow$   & change follows the prompt        & renders, CLIP \\
 & Mono$\uparrow$       & edit grows with strength         & renders, CLIP + DreamSim \\
 & Smooth$\downarrow$   & no jumps between strengths       & renders, LPIPS \\
 & ULIP-dir$\uparrow$   & change follows the prompt        & mesh, ULIP-2 \\
 & Mono-3D$\uparrow$    & edit grows with strength         & mesh, ULIP-2 \\
 & Smooth-3D$\downarrow$& no jumps between strengths       & mesh, Chamfer \\
\midrule
\multirow{7}{*}{\rotatebox{90}{Edit}}
 & CLIP-T$\uparrow$     & match to target prompt           & renders, CLIP \\
 & ULIP-T$\uparrow$     & match to target prompt           & mesh, ULIP-2 \\
 & LPIPS$\downarrow$    & perceptual distance to Ref.      & renders \\
 & DreamSim$\downarrow$ & perceptual distance to Ref.      & renders \\
 & C-Hist$\downarrow$   & color distribution vs.\ Ref.     & renders, RGB histograms \\
 & ULIP-Ref$\uparrow$   & similarity to Ref.               & mesh, ULIP-2 \\
 & CD$\downarrow$       & shape distance to Ref.           & mesh, Chamfer \\
\bottomrule
\end{tabular}
}
\end{table}

\section{User Study}
\label{sec:appendix_userstudy}
We further evaluate the methods with a user study. Each trial shows the full sweep of strengths of two methods on the same asset and concept, with every strength rendered from four views. As a reference for the concept, users are given its name and three images edited by Qwen-Image-Edit toward it, each of a different object from those in the study. They are asked which of the two sweeps better represents the concept and is more consistent, both across views and across strengths. Each method generates its sweep over its own range of strengths. So that the methods are compared at the same levels of editing, and with the same number of strengths shown for each, we normalize every range to $[0, 1]$ only when displaying it to the users. One of the two methods is always \ourmethod, and the other is chosen at random between FlowSlider and Kontinuous Kontext. The two sweeps are shown in random left-right order. All 25 participants complete the same 40 trials, covering 40 concepts and 33 objects. \ourmethod is preferred in 77.8\% of the comparisons.

\section{Ablations}
\label{sec:appendix_ablations}
This section reports the full tables of the ablations summarized in the main paper. All variants are evaluated on the 50 seen concepts and 20 test objects, with the coarser strength grid of \cref{sec:appendix_protocol}. Edit metrics are reported at $\alpha{=}1.3$ and slider metrics over the whole sweep. Each table changes one component of \ourmethod and keeps the rest fixed.

\minisection{Loss.}
\cref{tab:ablation_losses_full} extends \cref{tab:ablation_losses} of the main paper to all metrics. It starts from $\mathcal{L}_{\mathrm{edit}}$ alone and adds the two auxiliary losses. $\mathcal{L}_{\mathrm{res}}$ is the term that improves the edit: with it, the edits follow the prompt more closely (CLIP-dir $0.053\rightarrow0.061$, ULIP-dir $0.046\rightarrow0.054$) and are closer to the reference on all image and 3D reference metrics except CD. Without $\mathcal{L}_{\varnothing}$, however, the 3D sweeps become less smooth (Smooth-3D $0.350$ vs.\ $0.324$), because the neutral prediction that the residual is measured against is not supervised. $\mathcal{L}_{\varnothing}$ alone performs like the baseline, but combined with $\mathcal{L}_{\mathrm{res}}$ it restores the baseline's 3D smoothness and keeps the edit gains. The full model has less smooth renders than the baseline (Smooth $0.505$ vs.\ $0.453$), at a similar monotonicity.

\minisection{Number of adapter layers.}
\cref{tab:ablation_adapter_layers} varies how many gated cross-attention adapters are inserted into DINOv3: one before every block (24), every other block (12, as in \ourmethod), every fourth block (6), or every eighth block (3). The results barely depend on this choice. Prompt alignment is the same for all variants, and similarity to the reference improves only slightly with more layers (DreamSim $0.208$ with 3 layers, $0.202$ with 24). The slider metrics show no consistent trend: 24 layers give the smoothest renders, 12 layers the smoothest 3D sweeps (Smooth-3D $0.323$), and 3 layers the most monotonic sweeps. We keep 12 layers, which rank first or second on most metrics, give the smoothest 3D sweeps, and have half the trainable parameters of 24.

\minisection{Steering.}
\cref{tab:abl_components} compares the interpolation rule of \ourmethod with two alternatives. The \emph{random direction} variant keeps the per-token norm of each adapter update but replaces its direction with a random one. It changes the asset much more than \ourmethod (DreamSim $0.481$ vs.\ $0.205$), but the change does not follow the attribute: both direction metrics fall to $0.011$. The edits of \ourmethod therefore come from the learned direction of the updates, not from their magnitude. \emph{Feature interpolation} (\cref{eq:lin}) mixes the two endpoints before the generator rather than inside its cross-attention (\cref{eq:morph}). It is a strong alternative: all edit metrics stay within 1\% of \ourmethod, and the rendered sweeps are smoother (Smooth $0.460$ vs.\ $0.505$). Attention interpolation, however, gives smoother 3D sweeps (Smooth-3D $0.323$ vs.\ $0.358$) and more monotonic sweeps, both rendered and in 3D. Since \ourmethod produces 3D assets, we use attention interpolation.

\minisection{Text encoder.}
\cref{tab:ablation_text_encoder} replaces the frozen CLIP ViT-L/14 text encoder $\tau$ with the text encoders of SigLIP-B, RoBERTa-L, and T5-L. Each variant is retrained on all 1{,}444 training concepts. All four encoders give similar results, so \ourmethod does not depend on a specific text encoder. CLIP is best or second best on every metric except Smooth. RoBERTa-L gives the smoothest sweeps, but is further from the reference (DreamSim $0.215$ vs.\ $0.205$). We keep CLIP because it matches or outperforms the other encoders and is smaller than RoBERTa-L and T5-L.

\begin{table}[t]
\centering
\caption{\textbf{Number of adapter layers ablation} on the 50 seen concepts and 20 test objects. Edit metrics at
$\alpha{=}1.3$; slider metrics over the whole sweep. Best in bold, second underlined.}
\label{tab:ablation_adapter_layers}
\small
\setlength{\tabcolsep}{4pt}
\begin{tabular}{@{}lcccc@{}}
\toprule
 & 24 & 12 (\emph{SteerSlider}) & 6 & 3 \\
\midrule
CLIP-T $\uparrow$            & \underline{0.195} & \textbf{0.196} & \underline{0.195} & \textbf{0.196} \\
LPIPS $\downarrow$           & \textbf{0.121} & \underline{0.123} & \underline{0.123} & 0.124 \\
DreamSim $\downarrow$        & \textbf{0.202} & \underline{0.205} & 0.207 & 0.208 \\
C-Hist $\downarrow$          & \textbf{0.580} & 0.587 & \underline{0.583} & 0.586 \\
\midrule
ULIP-T $\uparrow$            & \underline{0.137} & \textbf{0.138} & \textbf{0.138} & \textbf{0.138} \\
CD ($\times10^{-3}$) $\downarrow$ & \textbf{3.583} & \underline{3.604} & 3.626 & 3.620 \\
ULIP-Ref $\uparrow$          & \underline{0.857} & \textbf{0.858} & 0.855 & 0.855 \\
\midrule
Mono $\uparrow$              & 0.566 & 0.568 & \underline{0.570} & \textbf{0.574} \\
Smooth $\downarrow$          & \textbf{0.449} & 0.505 & \underline{0.459} & 0.486 \\
CLIP-dir $\uparrow$          & \underline{0.060} & \textbf{0.061} & \underline{0.060} & \textbf{0.061} \\
\midrule
Smooth-3D $\downarrow$       & \underline{0.334} & \textbf{0.323} & 0.347 & 0.342 \\
Mono-3D $\uparrow$           & \underline{0.589} & \underline{0.589} & 0.586 & \textbf{0.592} \\
ULIP-dir $\uparrow$          & \underline{0.053} & \textbf{0.054} & \textbf{0.054} & \underline{0.053} \\
\bottomrule
\end{tabular}
\end{table}

\begin{table}[t]
\centering
\caption{\textbf{Steering ablation} on the 50 seen concepts and 20 test objects. Edit metrics at $\alpha{=}1.3$; slider metrics over all strengths. \emph{Attention interp.}: the cross-attention outputs of the two endpoints are interpolated inside the generator (\cref{eq:morph}), as in \ourmethod. \emph{Feature interp.}: the features are interpolated before the generator (\cref{eq:lin}). \emph{Random dir.}: adapter updates keep their norm but take a random direction. Best in bold, second underlined.}
\label{tab:abl_components}
\small
\setlength{\tabcolsep}{3pt}
\begin{tabular}{@{}lccc@{}}
\toprule
 & Attention interp. (ours) & Feature interp. & Random dir. \\
\midrule
CLIP-T $\uparrow$ & \textbf{0.196} & \underline{0.195} & 0.165 \\
LPIPS $\downarrow$ & \underline{0.123} & \textbf{0.122} & 0.218 \\
DreamSim $\downarrow$ & \underline{0.205} & \textbf{0.203} & 0.481 \\
C-Hist $\downarrow$ & \textbf{0.587} & \textbf{0.587} & \underline{0.824} \\
\midrule
ULIP-T $\uparrow$ & \textbf{0.138} & \textbf{0.138} & \underline{0.098} \\
CD ($\times10^{-3}$) $\downarrow$ & \underline{3.604} & \textbf{3.583} & 11.385 \\
ULIP-Ref $\uparrow$ & \textbf{0.858} & \underline{0.857} & 0.545 \\
\midrule
Mono $\uparrow$ & \textbf{0.568} & \underline{0.562} & 0.478 \\
Smooth $\downarrow$ & \underline{0.505} & \textbf{0.460} & 0.646 \\
CLIP-dir $\uparrow$ & \textbf{0.061} & \textbf{0.061} & \underline{0.011} \\
\midrule
Smooth-3D $\downarrow$ & \textbf{0.323} & \underline{0.358} & 0.381 \\
Mono-3D $\uparrow$ & \textbf{0.589} & \underline{0.581} & 0.488 \\
ULIP-dir $\uparrow$ & \textbf{0.054} & \textbf{0.054} & \underline{0.011} \\
\bottomrule
\end{tabular}
\end{table}

\begin{table}[t]
\centering
\caption{\textbf{Generalization to unseen concepts.} Unseen concepts are
grouped by CLIP text similarity to the nearest training concept (100 test objects;
edit metrics at $\alpha{=}1.3$, slider metrics over the whole sweep). Full table in \cref{tab:generalization} (\supp).}
\vspace{-3mm}
\label{tab:generalization_main}
\small
\setlength{\tabcolsep}{4pt}
\begin{tabular}{@{}lccccc@{}}
\toprule
 & & \multicolumn{4}{c}{unseen} \\
\cmidrule(l){3-6}
 & seen & all & near & mid & far \\
\midrule
CLIP-T $\uparrow$      & 0.197 & 0.193 & 0.202 & 0.192 & 0.186 \\
ULIP-T $\uparrow$      & 0.139 & 0.135 & 0.144 & 0.129 & 0.131 \\
DreamSim $\downarrow$  & 0.205 & 0.280 & 0.246 & 0.310 & 0.284 \\
\midrule
CLIP-dir $\uparrow$    & 0.062 & 0.063 & 0.079 & 0.060 & 0.048 \\
ULIP-dir $\uparrow$    & 0.055 & 0.059 & 0.076 & 0.054 & 0.045 \\
Mono $\uparrow$        & 0.570 & 0.591 & 0.595 & 0.599 & 0.576 \\
Mono-3D $\uparrow$     & 0.590 & 0.601 & 0.623 & 0.597 & 0.581 \\
Smooth $\downarrow$    & 0.473 & 0.408 & 0.383 & 0.403 & 0.439 \\
Smooth-3D $\downarrow$ & 0.336 & 0.328 & 0.327 & 0.332 & 0.324 \\
\bottomrule
\end{tabular}
\vspace{-5mm}
\end{table}

\begin{table*}[p]
\begin{minipage}[t][\textheight][t]{\linewidth}
{%
\renewenvironment{table}[1][]{}{}%
\renewenvironment{table*}[1][]{}{}%
\begin{table*}[t]
\centering
\caption{\textbf{Generalization to unseen concepts} with \ourmethod, by concept group (number of concepts), on the full test set of 100 objects. Edit metrics at $\alpha{=}1.3$; slider metrics over the whole sweep.}
\label{tab:generalization}
\begin{tabular}{@{}lcccccc@{}}
\toprule
 & seen (50) & unseen (50) & unseen near (17) & unseen mid (17) & unseen far (16) & all (100) \\
\midrule
CLIP-T $\uparrow$ & 0.197 & 0.193 & 0.202 & 0.192 & 0.186 & 0.195 \\
LPIPS $\downarrow$ & 0.125 & 0.145 & 0.133 & 0.153 & 0.148 & 0.135 \\
DreamSim $\downarrow$ & 0.205 & 0.280 & 0.246 & 0.310 & 0.284 & 0.242 \\
C-Hist $\downarrow$ & 0.588 & 0.712 & 0.640 & 0.768 & 0.728 & 0.650 \\
\midrule
ULIP-T $\uparrow$ & 0.139 & 0.135 & 0.144 & 0.129 & 0.131 & 0.137 \\
CD ($\times 10^{-3}$) $\downarrow$ & 3.645 & 3.716 & 3.640 & 3.773 & 3.737 & 3.681 \\
ULIP-Ref $\uparrow$ & 0.857 & 0.825 & 0.848 & 0.807 & 0.818 & 0.841 \\
\midrule
Mono $\uparrow$ & 0.570 & 0.591 & 0.595 & 0.599 & 0.576 & 0.580 \\
Smooth $\downarrow$ & 0.473 & 0.408 & 0.383 & 0.403 & 0.439 & 0.441 \\
CLIP-dir $\uparrow$ & 0.062 & 0.063 & 0.079 & 0.060 & 0.048 & 0.063 \\
\midrule
Smooth-3D $\downarrow$ & 0.336 & 0.328 & 0.327 & 0.332 & 0.324 & 0.332 \\
Mono-3D $\uparrow$ & 0.590 & 0.601 & 0.623 & 0.597 & 0.581 & 0.595 \\
ULIP-dir $\uparrow$ & 0.055 & 0.059 & 0.076 & 0.054 & 0.045 & 0.057 \\
\bottomrule
\end{tabular}
\end{table*}

\vspace{8mm}
\begin{minipage}[t]{0.45\linewidth}
\centering
\caption{\textbf{Comparison with text-driven sliders} on 50 unseen concepts and 100 test objects. Edit metrics use each method's most-voted $\alpha$; slider metrics over its whole sweep. Best in bold, second underlined.}
\label{tab:compare_unseen100}
\small
\setlength{\tabcolsep}{3pt}
\begin{tabular}{lccc}
\toprule
 & Ours & FlowSlider & Kontinuous Kontext \\
 & ($\alpha=1.3$) & ($\alpha=6.5$) & ($\alpha=0.8$) \\
\midrule
CLIP-T $\uparrow$ & \textbf{0.193} & 0.168 & \underline{0.177} \\
LPIPS-Ref $\downarrow$ & \underline{0.145} & 0.166 & \textbf{0.142} \\
DreamSim-Ref $\downarrow$ & \underline{0.280} & 0.343 & \textbf{0.275} \\
C-Hist-Ref $\downarrow$ & \underline{0.712} & 0.783 & \textbf{0.700} \\
\midrule
ULIP-T $\uparrow$ & \textbf{0.135} & 0.112 & \underline{0.128} \\
CD-Ref ($\times 10^{-3}$) $\downarrow$ & \textbf{3.716} & 4.135 & \underline{3.828} \\
ULIP-Ref $\uparrow$ & \textbf{0.825} & 0.765 & \underline{0.808} \\
\midrule
Mono $\uparrow$ & \textbf{0.572} & 0.410 & \underline{0.456} \\
Smooth $\downarrow$ & \textbf{0.528} & 1.655 & \underline{1.054} \\
CLIP-dir $\uparrow$ & \underline{0.051} & 0.030 & \textbf{0.052} \\
\midrule
Smooth-3D $\downarrow$ & \textbf{0.353} & 1.397 & \underline{1.214} \\
Mono-3D $\uparrow$ & \textbf{0.573} & 0.420 & \underline{0.479} \\
ULIP-dir $\uparrow$ & \underline{0.048} & 0.028 & \textbf{0.051} \\
\bottomrule
\end{tabular}
\end{minipage}\hfill
\begin{minipage}[t]{0.53\linewidth}
\raggedleft\small\setlength{\tabcolsep}{2pt}
\begin{table}[t]
\centering
\caption{\textbf{Text encoder ablation} on the 50 seen concepts and 20 test objects. Edit metrics at each method's alpha (the alpha best on the most edit metrics); slider metrics over its whole sweep. Best in bold, second underlined.}
\label{tab:ablation_text_encoder}
\begin{tabular}{lcccc}
\toprule
 & CLIP-L & SigLIP-B & RoBERTa-L & T5-L \\
 & ($\alpha=1.3$) & ($\alpha=1.3$) & ($\alpha=1.3$) & ($\alpha=1.3$) \\
\midrule
CLIP-T $\uparrow$ & \textbf{0.196} & \underline{0.195} & \underline{0.195} & \textbf{0.196} \\
LPIPS-Ref $\downarrow$ & \underline{0.123} & \textbf{0.122} & 0.126 & 0.125 \\
DreamSim-Ref $\downarrow$ & \textbf{0.205} & \underline{0.206} & 0.215 & 0.211 \\
C-Hist-Ref $\downarrow$ & \underline{0.587} & 0.592 & 0.594 & \textbf{0.585} \\
\midrule
ULIP-T $\uparrow$ & \textbf{0.138} & 0.136 & \underline{0.137} & \underline{0.137} \\
CD-Ref ($\times 10^{-3}$) $\downarrow$ & \underline{3.604} & \textbf{3.588} & 3.639 & 3.614 \\
ULIP-Ref $\uparrow$ & \textbf{0.858} & \underline{0.856} & 0.852 & 0.854 \\
\midrule
Mono $\uparrow$ & \textbf{0.568} & 0.563 & \underline{0.567} & 0.565 \\
Smooth $\downarrow$ & 0.505 & 0.483 & \textbf{0.467} & \underline{0.481} \\
CLIP-dir $\uparrow$ & \underline{0.061} & 0.059 & 0.059 & \textbf{0.062} \\
\midrule
Smooth-3D $\downarrow$ & \underline{0.323} & 0.325 & \textbf{0.317} & 0.335 \\
Mono-3D $\uparrow$ & \textbf{0.589} & 0.582 & \underline{0.588} & \underline{0.588} \\
ULIP-dir $\uparrow$ & \textbf{0.054} & \underline{0.053} & \underline{0.053} & \underline{0.053} \\
\bottomrule
\end{tabular}
\end{table}
\end{minipage}
}%
\end{minipage}
\end{table*}

\begin{table}[t]
\centering
\caption{\textbf{Loss ablation, all metrics,} on the 50 seen concepts and 20 test objects. Edit metrics at $\alpha{=}1.3$; slider metrics over the whole sweep. Best in bold, second underlined.}
\label{tab:ablation_losses_full}
\small
\setlength{\tabcolsep}{4pt}
\begin{tabular}{@{}lcccc@{}}
\toprule
 & $\mathcal{L}_{\mathrm{edit}}$ only & \ourmethod & w/o $\mathcal{L}_{\varnothing}$ & w/o $\mathcal{L}_{\mathrm{res}}$ \\
\midrule
CLIP-T $\uparrow$ & 0.193 & \textbf{0.196} & \underline{0.195} & 0.193 \\
LPIPS $\downarrow$ & \underline{0.124} & \textbf{0.123} & \textbf{0.123} & \underline{0.124} \\
DreamSim $\downarrow$ & 0.215 & \textbf{0.205} & \underline{0.206} & 0.215 \\
C-Hist $\downarrow$ & 0.596 & \underline{0.587} & \textbf{0.580} & 0.594 \\
\midrule
ULIP-T $\uparrow$ & 0.132 & \textbf{0.138} & \textbf{0.138} & \underline{0.133} \\
CD ($\times 10^{-3}$) $\downarrow$ & \textbf{3.596} & 3.604 & 3.614 & \underline{3.598} \\
ULIP-Ref $\uparrow$ & 0.847 & \textbf{0.858} & \underline{0.857} & 0.849 \\
\midrule
Mono $\uparrow$ & \textbf{0.570} & 0.568 & 0.561 & \underline{0.569} \\
Smooth $\downarrow$ & \textbf{0.453} & 0.505 & \underline{0.486} & \textbf{0.453} \\
CLIP-dir $\uparrow$ & \underline{0.053} & \textbf{0.061} & \textbf{0.061} & \underline{0.053} \\
\midrule
Smooth-3D $\downarrow$ & \underline{0.324} & \textbf{0.323} & 0.350 & \textbf{0.323} \\
Mono-3D $\uparrow$ & 0.571 & \textbf{0.589} & \underline{0.587} & 0.584 \\
ULIP-dir $\uparrow$ & 0.046 & \textbf{0.054} & \textbf{0.054} & \underline{0.047} \\
\bottomrule
\end{tabular}
\end{table}

\section{Generalization}
\label{sec:appendix_generalization}
\cref{tab:generalization} reports all metrics on the 50 seen and 50 unseen concepts of the full test set (100 objects). To measure how far each unseen concept is from the training data, we embed all concept names with the CLIP text encoder and take the cosine similarity $s$ to the nearest training concept. We group the unseen concepts by $s$ into near ($s\geq0.81$, 17 concepts), mid ($0.73\leq s<0.81$, 17), and far ($s<0.73$, 16).

Averaged over unseen concepts, prompt alignment drops only slightly (CLIP-T $-2.0\%$, ULIP-T $-2.9\%$). Per tier, near concepts score slightly above seen ones, while mid and far concepts score up to 5.6\% lower on CLIP-T and 7.2\% lower on ULIP-T. The edit direction shows the trend more clearly: CLIP-dir falls from 0.079 (near) to 0.048 (far), against 0.062 for seen concepts, and ULIP-dir follows. Similarity to the references decreases more (DreamSim $+37\%$, C-Hist $+21\%$), while geometry changes little (CD $+2\%$). Since the references come from the editor used for training, edits on unseen concepts express the concept but differ more from the editor's rendition of it. The slider metrics remain at seen-concept levels in all tiers: Mono, Mono-3D, and Smooth are even slightly better, and Smooth-3D is unchanged.

\section{Part-based Slider}\label{sec:appendix_parts}

This section details the part-level slider and shows qualitative results.

\paragraph{Surface sampling.} P3-SAM~\cite{ma2026p} assigns a part index to each mesh face. We map its output mesh back to the \([-0.5,0.5]^3\) box of the structured latents and uniformly sample \(200\)k points on the surface, with each point inheriting the label of its corresponding face.

\paragraph{Selecting the target part.} SAM~3~\cite{carion2026sam} segments the text-specified part (e.g., hat) in the front conditioning view. To exclude occluded and back-facing samples, we project the samples into this view using its rendering camera and retain only the frontmost sample per pixel via z-buffer. For each P3-SAM part, we compute the fraction of its visible samples inside the SAM~3 mask. If this fraction exceeds 80\%, the whole part is selected, including its occluded and back-facing samples; if it falls below 20\%, the part is discarded. For intermediate fractions, the part likely merges with another region, so we select per sample: a visible sample is selected if it falls inside the mask, and an occluded one inherits the decision of its nearest visible sample within the same part.

\paragraph{From samples to voxels.} The sparse structure \(\mathcal{S}\) is the set of occupied voxels of a \(32^3\) grid over the same box. Each voxel adopts the label of its nearest surface sample, yielding the binary mask \(\mathbf{m}\).

\paragraph{Compositing.} 
Since self-attention in the flow model allows the edited region to influence voxels outside it, varying the strength across voxels during sampling (\(\alpha\) inside the mask and \(0\) outside) fails to keep the rest of the asset fixed. We instead composite two finished generations. Let \(\mathbf{z}^{\alpha}\) denote the geometry and material latents generated via Eq.~(13) at strength \(\alpha\). The part-level slider then outputs:
\begin{equation}
\mathbf{z}^{\alpha}_{\text{part}} = \mathbf{m}\odot\mathbf{z}^{\alpha} + (1-\mathbf{m})\odot\mathbf{z}^{0}.
\end{equation}
All strengths share \(\mathcal{S}\) and the initial noise, ensuring voxel-wise alignment between the two latents. Outside \(\mathbf{m}\), the asset remains identical to the unedited version for every \(\alpha\), while inside it matches the whole object slider. The latents at \(\alpha{=}0\) are generated once and reused across all strengths. Consequently, a part-level sweep incurs the same cost as a whole-object sweep, with no training or per-asset optimization required. 

\begin{figure*}[t]
    \centering
    \includegraphics[width=\linewidth]{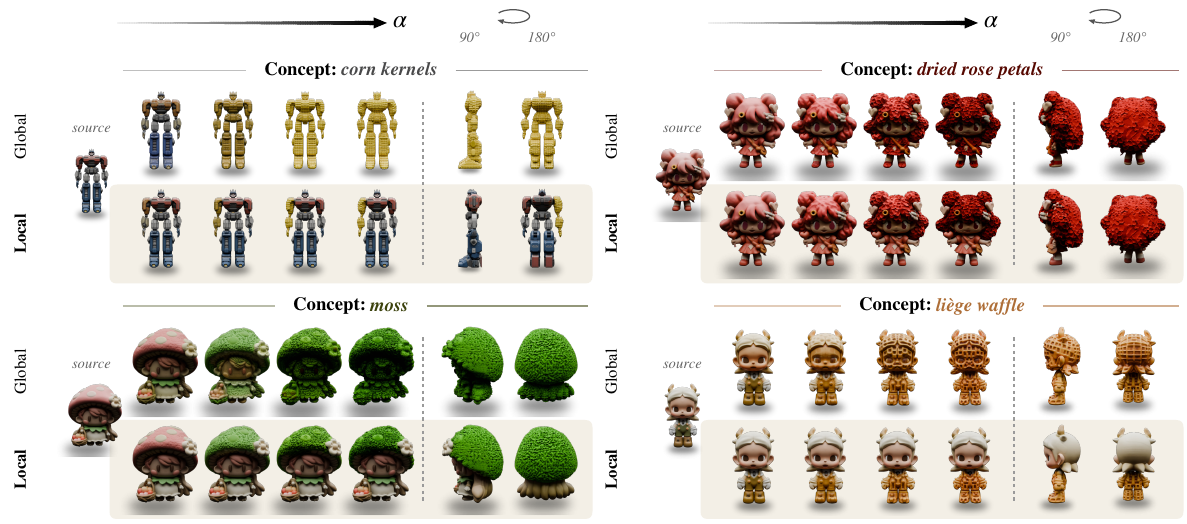}
    \caption{\textbf{Part level slider.} For each concept, the \emph{Global} row applies the slider to the whole asset, while the \emph{Local} row restricts it to a single part: the arms (\emph{corn kernels}), the hair (\emph{dried rose petals}), the cap (\emph{moss}), and the body (\emph{li\`ege waffle}). Columns show editing results with increasing strength, with two additional views at the maximum \(\alpha\).} 
    \label{fig:part-level results}
\end{figure*}

\cref{fig:part-level results} visualizes the part-level slider results alongside their corresponding global slider results. While the global slider affects the whole asset, the part-level slider localizes the edits to the target part (\eg, the cap or hair), leaving the rest of the object identical to the source.

\section{Failure Cases}
\label{sec:appendix_failures}
\begin{figure}[t]
  \centering
  \includegraphics[width=\linewidth]{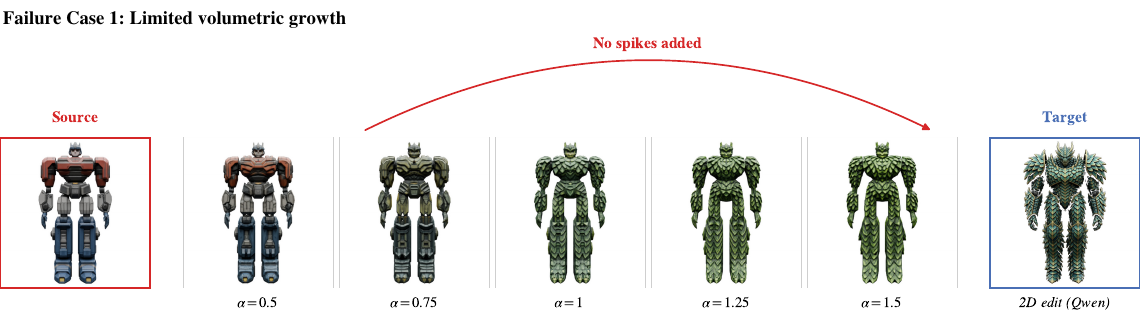}\\[2pt]
  \includegraphics[width=\linewidth]{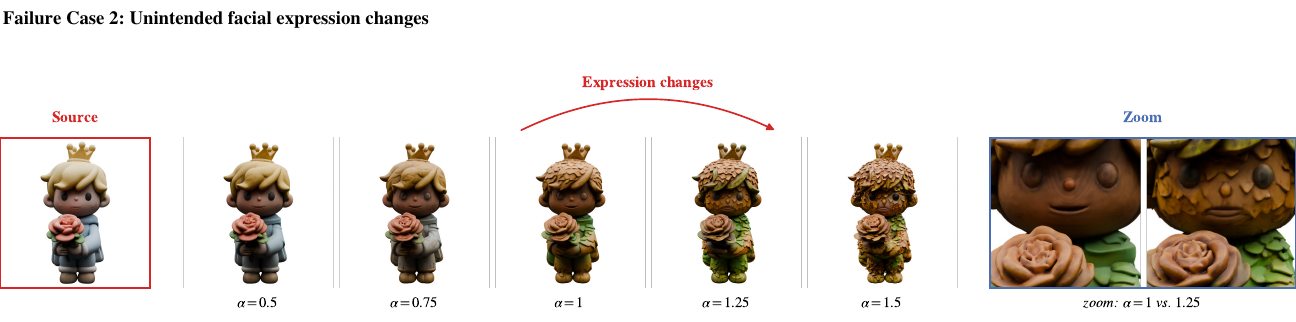}\\[2pt]
  \includegraphics[width=\linewidth]{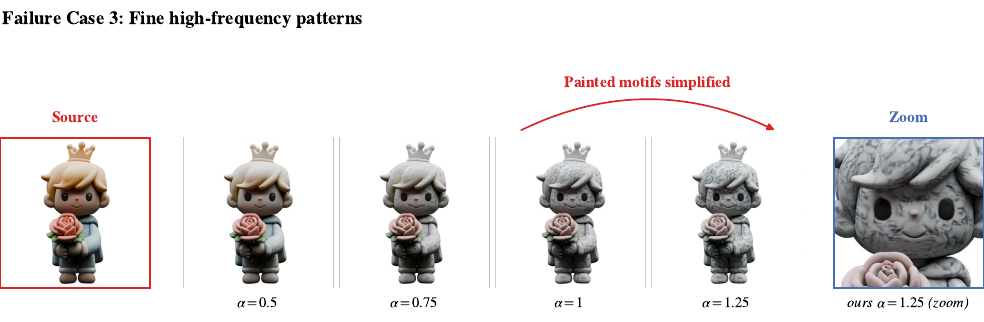}
  \caption{\textbf{Failure cases.}
  (1) \emph{dragon scales}: with the sparse structure fixed, the required outward relief to form 3D scales cannot be generated.
  (2) \emph{Autumn leaves}: the edit also changes the facial expression.
  (3) \emph{Blue and white porcelain}: the fine painted pattern is simplified into generic veining.}
  \label{fig:failure_cases}
\end{figure}

We observe three failure modes, as shown in Fig.~\ref{fig:failure_cases}.

As shown in Failure Case 1 of \cref{fig:failure_cases} our slider edits the structured latents while keeping the sparse structure \(\mathcal{S}\) of the source asset fixed. This design choice has a clear trade-off: it guarantees strict identity and pose preservation throughout the entire slider, but prevents the model from generating geometry that extends beyond the original boundary. Consequently, when a concept requires adding large volumes or outward extensions, the model cannot produce the required structural expansion.

In Failure Case~2, \emph{autumn leaves} turns the hair and clothes into foliage as intended, but at large \(\alpha\) the character's expression changes as well: the smiling mouth turns sad.
 
In Failure Case~3, the edit is expressed on a \(32^3\) sparse grid of latent vectors decoded to higher-resolution geometry and texture. Patterns finer than one voxel are hard to express on this grid: the delicate painted motifs of \emph{blue-and-white porcelain} are replaced by generic, marble-like veining, although the overall material (white glaze with blue-grey tones) is captured.

\section{Combining Concepts}
\label{sec:appendix_combos}
Since \ourmethod reads the attribute as free text through a frozen text encoder, concepts can be combined without any retraining. We show three ways to do so, all with the same object and strengths as the other qualitative figures.

\begin{figure*}[p]
\begin{minipage}[t][\textheight][t]{\linewidth}
    \centering
    \includegraphics[width=0.92\linewidth]{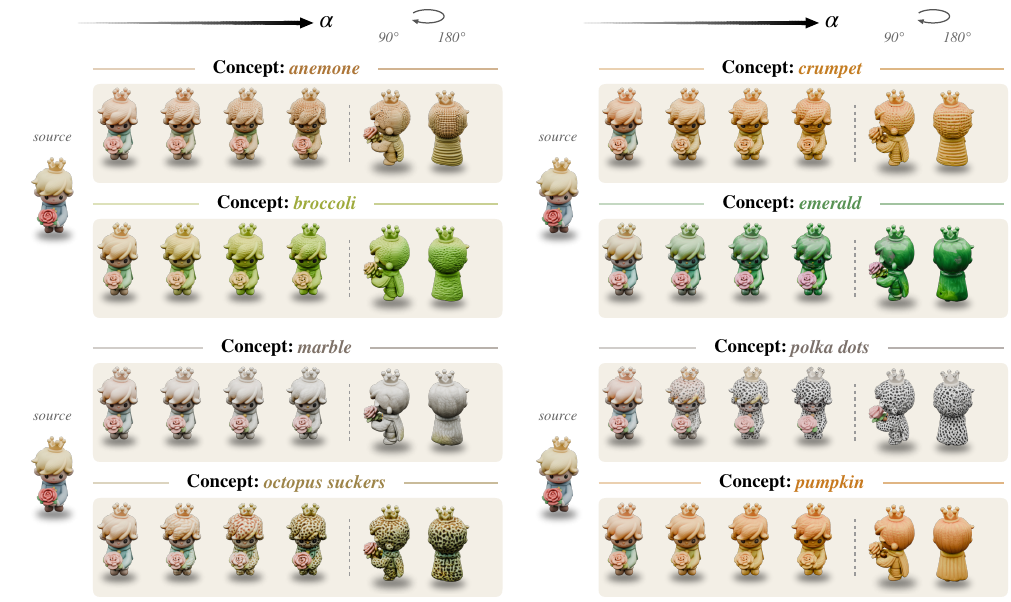}
    \caption{\textbf{Unseen concepts of the word-disjoint split.} Sweeps of \ourmethod, trained on the word-disjoint split, for eight unseen concepts that share no words with the training concepts, applied to one test object. Each row shows increasing strengths $\alpha$ from the frontal view, followed by the strongest edit rotated by $90^\circ$ and $180^\circ$.}
    \label{fig:wordsplit_qual}

    \vfill

    \centering
    \includegraphics[width=0.92\linewidth]{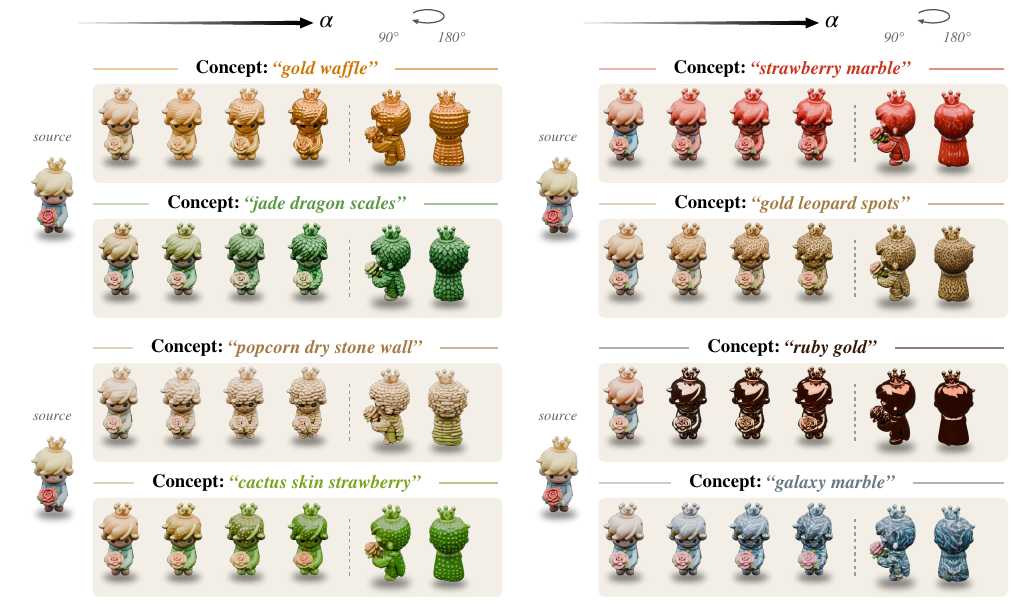}
    \caption{\textbf{Combined prompts.} Sweeps of \ourmethod for prompts that join two training concepts, which never appear together in training. Each row shows increasing strengths $\alpha$ from the frontal view, followed by the strongest edit rotated by $90^\circ$ and $180^\circ$.}
    \label{fig:combos}
\end{minipage}
\end{figure*}

\minisection{Combined prompts.}
We join the names of two training concepts into a single prompt, such as ``gold waffle'' or ``jade dragon scales'', and use it as $c$. No combined prompt appears in training. \cref{fig:combos} shows that the model mixes the two concepts into one coherent attribute rather than applying only one of them. For example, ``gold waffle'' gives a golden waffle grid, ``strawberry marble'' a red marble with veins, and ``jade dragon scales'' green scales that change the surface geometry. In each case, the model combines the two concepts.

\begin{figure*}[p]
\begin{minipage}[t][\textheight][t]{\linewidth}
    \centering
    \includegraphics[width=0.92\linewidth]{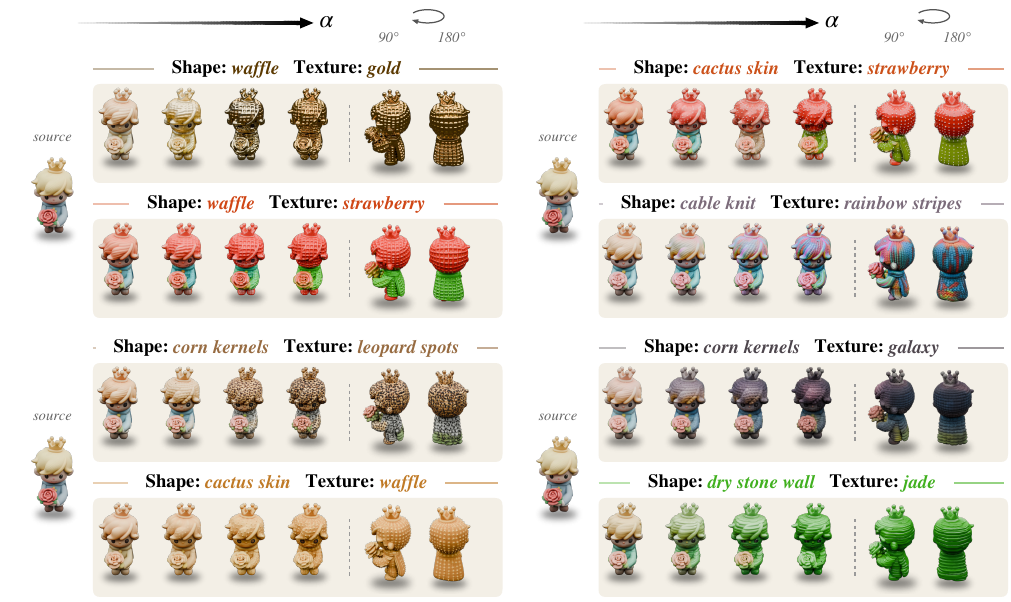}
    \caption{\textbf{Shape and texture from different concepts.} The geometry stage of TRELLIS.2 is steered by the \emph{shape} concept and the material stage by the \emph{texture} concept, with the same $\alpha$. Each row shows increasing strengths $\alpha$ from the frontal view, followed by the strongest edit rotated by $90^\circ$ and $180^\circ$.}
    \label{fig:shape_texture}

    \vfill

    \centering
    \includegraphics[width=0.92\linewidth]{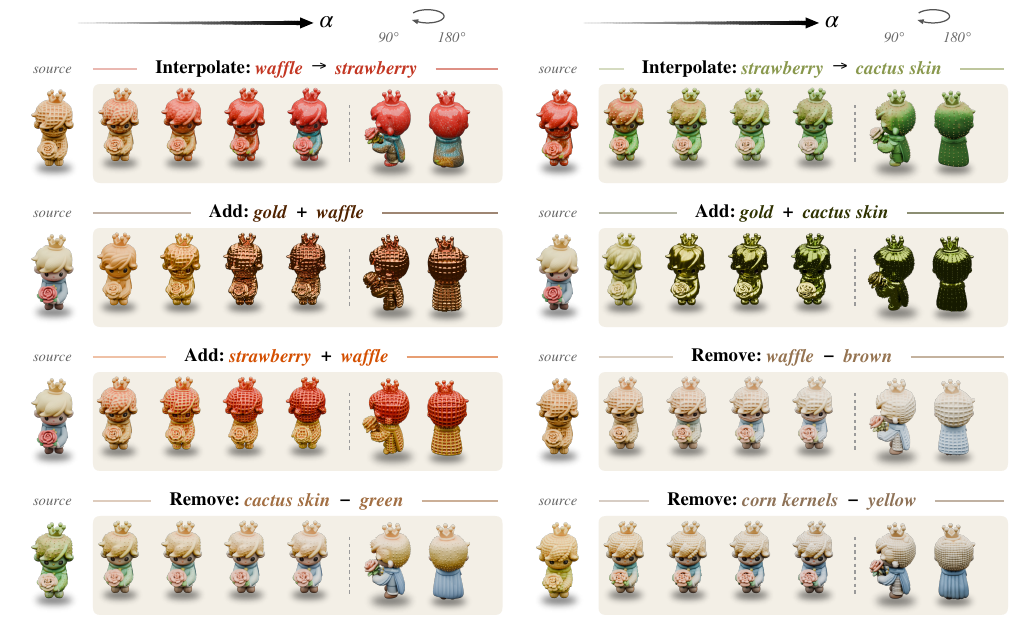}
    \caption{\textbf{Concept algebra} in feature space (\cref{eq:algebra}). \emph{Interpolate} moves from one concept to another, \emph{Add} applies two concepts together, and \emph{Remove} subtracts one concept from another. The \emph{source} tile is the first concept alone for Interpolate and Remove, and the input asset for Add. Each row shows strengths $\alpha\in\{0.5,0.75,1,1.25\}$ from the frontal view, followed by the strongest edit rotated by $90^\circ$ and $180^\circ$.}
    \label{fig:concept_algebra}
\end{minipage}
\end{figure*}

\minisection{Shape and texture from different concepts.}
The two steered stages of \cref{eq:slider3d} control different parts of the asset: the geometry stage its surface detail, and the material stage its appearance. We can therefore steer them with different prompts. Given two concepts $c_A$ and $c_B$, we compute $\mathbf{F}_1^A=f_\theta(x,c_A)$ and $\mathbf{F}_1^B=f_\theta(x,c_B)$. We then apply attention interpolation (\cref{eq:morph}) with $\mathbf{F}_1^A$ in the geometry stage and with $\mathbf{F}_1^B$ in the material stage, using the same $\alpha$ for both. \cref{fig:shape_texture} shows that the geometry follows $c_A$ and the appearance follows $c_B$. For example, waffle shape with strawberry texture gives a red asset with a waffle grid, and cable knit shape with rainbow stripes texture gives knitted geometry with rainbow colors. Unlike a combined prompt, this gives explicit control over which concept goes to geometry and which to appearance. Waffle shape with gold texture, for instance, gives a metallic gold waffle with deeper grid geometry than the combined prompt ``gold waffle'' in \cref{fig:combos}.

\minisection{Concept algebra.}
Since every transformed feature map has the same token layout as $\mathbf{F}_0=E(x)$, concepts can also be combined by arithmetic in feature space. For a concept $c_A$ we define its direction $\Delta_A=f_\theta(x,c_A)-\mathbf{F}_0$, computed token by token, and condition the generator on
\begin{equation}
\mathbf{F}=\mathbf{F}_0+\textstyle\sum_i w_i\,\Delta_i.
\label{eq:algebra}
\end{equation}
Each concept is embedded with its own prompt, so the combination happens in feature space rather than in text. We use three choices of weights:
\emph{Interpolate} $c_A\to c_B$ uses $(1-\alpha)\,\Delta_A+\alpha\,\Delta_B$ and moves from $c_A$ to $c_B$, extrapolating past $c_B$ for $\alpha>1$;
\emph{Add} $c_A+c_B$ uses $\alpha\,(\Delta_A+\Delta_B)$ and applies both concepts at once;
\emph{Remove} $c_B$ from $c_A$ uses $\Delta_A-\alpha\,\Delta_B$ and starts from $c_A$ alone.
The sparse structure $\mathcal{S}$, the initial noise and the deterministic sampler are shared by all strengths, as in \cref{sec:slider3d}, and both steered stages of \cref{eq:slider3d} receive the same $\mathbf{F}$. We evaluate these operations qualitatively and show the results in \cref{fig:concept_algebra}. Interpolating from waffle to strawberry gradually turns the waffle grid into a red strawberry surface. Adding gold and waffle gives a golden waffle grid. Removing brown from waffle keeps the grid but removes its color, and removing green from cactus skin keeps the spines while the color fades.

\end{document}